\pdfoutput=1
\documentclass[10pt,twocolumn,letterpaper]{article}

\usepackage[pagenumbers]{cvpr} % Page numbers enabled for arXiv

\makeatletter
\def\cvprsection{\@startsection{section}{1}{\z@}%
  {-6pt plus -1pt minus -1pt}{3pt}{\large\bf}}

\def\cvprsubsection{\@startsection{subsection}{2}{\z@}%
  {-5pt plus -1pt minus -1pt}{2pt}{\elvbf}}

\renewcommand\paragraph{\@startsection{paragraph}{4}{\z@}%
  {0.5ex \@plus 0.2ex \@minus 0.1ex}{-1em}{\normalfont\normalsize\bfseries}}
\makeatother

\usepackage{booktabs}
\usepackage[table]{xcolor}
\usepackage{graphicx}
\usepackage{pifont}
\newcommand{\cmark}{\ding{51}}
\newcommand{\xmark}{\ding{55}}
\usepackage{titletoc}
\usepackage{multirow}

\relax 

\definecolor{cvprblue}{rgb}{0.21,0.49,0.74}
\usepackage[breaklinks,colorlinks,allcolors=cvprblue]{hyperref}

\def\confName{CVPR}
\def\confYear{2027}

\title{EgoStage: Scene-Grounded Egocentric Video and 3D Hand Motion Generation}

\author{
Bikram Boote \quad
Ozgur Kara \quad
Junho Kim$^{\dagger}$ \quad
James M. Rehg$^{\dagger}$ \\[4pt]
University of Illinois Urbana-Champaign \\[2pt]
{\tt\small \{boote, okara2, arkimjh, jrehg\}@illinois.edu}
}

\begin{document}
%%%%%%%%%%%%%%%%%%%%%%%%%%%%%%%%%%%%%%%%%%%%%%%%%%%%%%%%%%%%%%%%%%%%%%%%%%%%%%%%%%%%%
\twocolumn[{%
    \renewcommand\twocolumn[1][]{#1}%
    \maketitle
    \centering
    \includegraphics[width=0.9\textwidth]{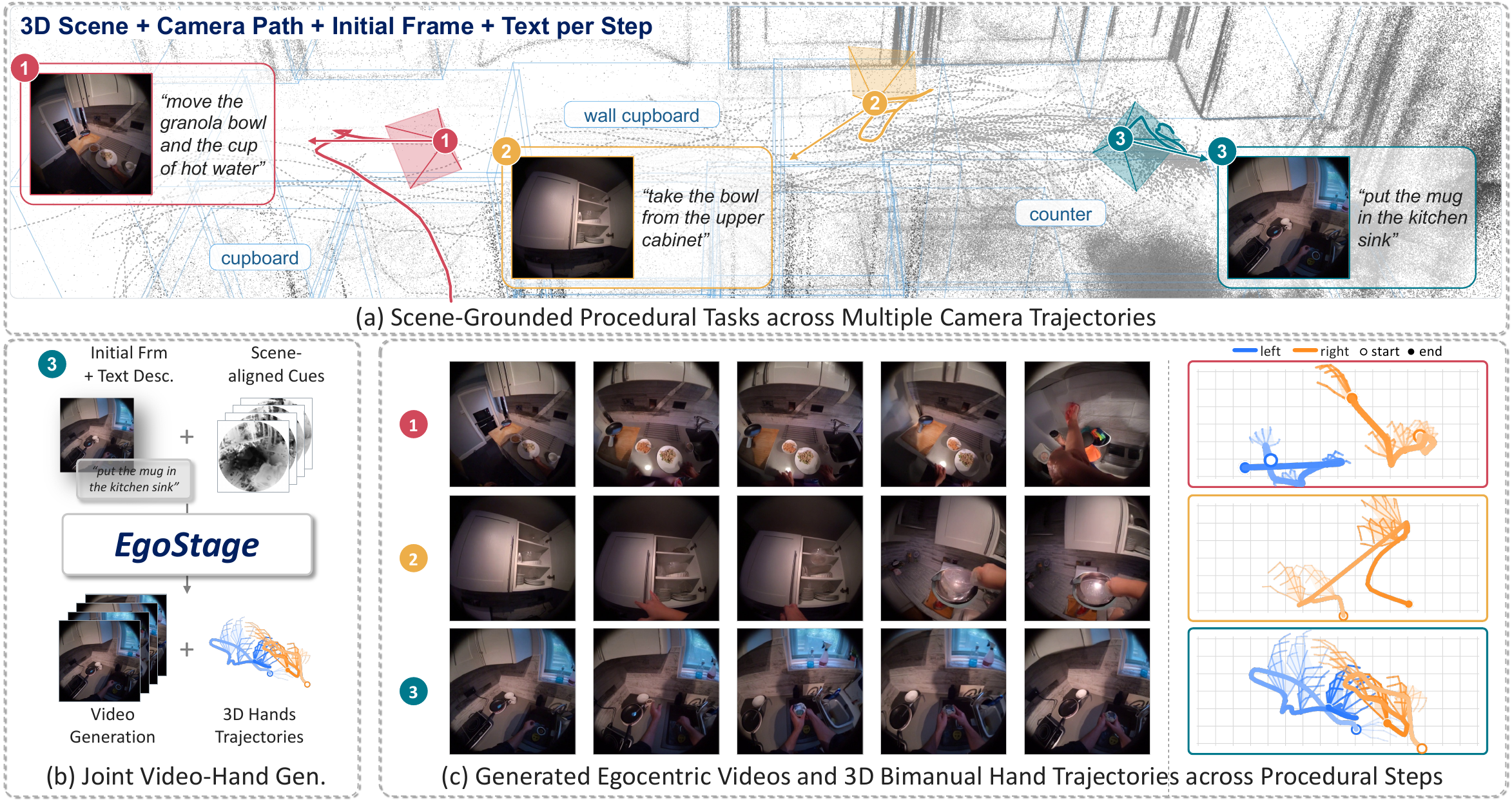}
    \vspace{-3.5mm}
    \captionof{figure}{Scene-grounded egocentric video and 3D hand generation for multi-step procedural activities within a shared 3D environment.}
    \label{fig:teaser}
    \vspace{7mm}
}]

\begingroup
\renewcommand\thefootnote{$\dagger$}
\footnotetext{Joint corresponding authors.}
\endgroup
%%%%%%%%%%%%%%%%%%%%%%%%%%%%%%%%%%%%%%%%%%%%%%%%%%%%%%%%%%%%%%%%%%%%%%%%%%%%%%%%%%%%%

\begin{abstract}
Everyday procedural activities require humans to move between multiple fixtures while manipulating objects, posing two challenges for egocentric video generation: maintaining spatial consistency under camera motion and modeling interactions that alter the environment. Existing scene-grounded HOI simulators rely on prescribed hand trajectories and rendered scene observations, while joint hand--video generators lack explicit grounding in the surrounding 3D environment. To bridge this gap, we introduce EgoStage, a unified diffusion framework that jointly generates egocentric video and 3D bimanual hand trajectories within real-world environments. Rather than prescribing future RGB scene appearance, EgoStage leverages view-aligned depth and semantic cues from reconstructed 3D environments to maintain spatial grounding while allowing interaction-induced visual changes. A temporal hand decoder predicts 3D trajectories directly from intermediate video diffusion features, eliminating the need for prescribed future hand motion. To support this formulation, we introduce an automated annotation pipeline that augments HD-EPIC with metric 3D hand trajectories, tracked object masks, and interaction labels, yielding EgoStage-Bench. Experiments on two unseen environments demonstrate strong video generation quality, alongside improved 3D hand trajectory accuracy and generalization to unseen datasets. Website: \url{https://egostage.github.io/}
\end{abstract}

\section{Introduction}
Modeling how human hands interact with and transform the physical world from a first-person perspective is a fundamental challenge in computer vision~\cite{ego4d, egoexo4d, hoi4d, hot3d}. A basic property of complex, real-world procedural tasks, like cooking a meal, is that actions are tied to specific scene contexts, which we refer to as fixtures following~\cite{perrett2025hd}, which arise naturally as the person moves through the 3D environment. This is illustrated in~\cref{fig:teaser}, which illustrates three fixtures corresponding to countertop, cupboard, and sink. Synthesizing realistic egocentric video of such \emph{multi-fixture} activities is a crucial capability for embodied AI~\cite{egomimic, liu2026egoengine}, enabling applications from robot demonstration learning to proactive Augmented Reality (AR) assistants~\cite{cannella2006prompting,mechling2008cooking,mcmahon2016arID,xu2026pro2assist}.

Accurate synthesis of multi-fixture activities requires two challenging tasks to be solved simultaneously: 1) maintaining 3D spatial consistency (\textit{i.e.,} correct 3D geometry of the visible background scene) under extended camera motion (\textit{i.e.,} linking between fixtures); and 2) accurately modeling hand--object interactions that alter the environment. Previous approaches have not been able to fully address these challenges and support multi-fixture synthesis. HOI generators primarily focus on localized tabletop interactions with limited camera motion, without explicit room-scale 3D scene grounding~\cite{handsonworld,hoque2026egodex}. Conversely, scene-grounded video generators~\cite{gen3c,xiao2026worldmem,li2025vmem,bai2026whole,e3c} can maintain viewpoint consistency but generally do not model dynamic HOI.

Two prior works, DWM~\cite{kim2026dexterous} and EgoSim~\cite{hao2026egosim}, are able to ground HOI generation in rendered 3D scene views, but cannot support our multi-fixture paradigm. DWM can only work with synthetic 3D environments to construct intermediate static RGB views and requires the hand movements to be predefined, which greatly limits both realism and flexibility. EgoSim, on the other hand, works with real-world scenes, but incrementally updates a scene model based on only the first frame, and cannot support substantial changes in the 3D scene over time. Recently, HandWorld~\cite{handworld} provides joint generation of video and 3D hand motion, but does not persistently ground the video generation in 3D. We address these limitations by jointly generating egocentric video and 3D hand motion using static geometry and semantics for spatial grounding, while allowing interaction-induced appearance changes to be synthesized.

In this paper, we present \textit{EgoStage}, the first unified framework for scene-grounded egocentric HOI generation that jointly synthesizes video and 3D bimanual hand trajectories under moving camera viewpoints. Given a coarse 3D scene, a camera trajectory, a text description, and an initial reference frame, \textit{EgoStage} generates an egocentric video and its corresponding 3D hand motion. Our framework introduces two key designs: (i) instead of relying on static RGB scene renderings, we leverage view-aligned geometric and semantic cues to preserve spatial consistency while allowing interaction-induced scene changes, and (ii) we predict 3D bimanual hand trajectories directly from intermediate video diffusion features, eliminating the need for prescribed future hand motion. To better capture fine-grained interactions, we further introduce a foreground-weighted training objective that emphasizes hand regions, while joint optimization with 3D hand supervision encourages the shared diffusion representations to capture both visual dynamics and structured hand motion.

Training and evaluating such a framework requires dense, spatially aligned interaction supervision that is not readily available in existing egocentric datasets. To address this, we construct \textit{EgoStage-Bench} by augmenting procedural recordings from HD-EPIC~\cite{perrett2025hd} through an automated annotation pipeline. The pipeline combines 3D hand reconstruction with metric camera alignment, temporally consistent object segmentation, and vision-language-based interaction state annotation. The resulting dataset provides 3D bimanual hand trajectories, tracked object masks, and hand--object interaction states synchronized with 6-DoF camera poses and reconstructed 3D environments, enabling scene-grounded video and 3D hand generation.

Through extensive evaluation on real-world environments, we demonstrate that \textit{EgoStage} achieves strong video generation quality with 20.58 PSNR and 0.295 LPIPS and improved hand-region fidelity, while jointly generating 3D hand trajectories. We further demonstrate the effectiveness of our scene-conditioning strategy across video backbones and its generalization to unseen datasets.

Our contributions are summarized as follows:
\begin{itemize}
    \item We introduce \textit{EgoStage}, a scene-grounded diffusion framework for joint egocentric video and 3D bimanual hand generation without future hand motion inputs.

    \item We construct \textit{EgoStage-Bench}, a densely annotated egocentric HOI dataset providing spatially aligned 3D hand trajectories, object masks, and interaction states.

    \item We demonstrate improved video fidelity and 3D hand trajectory accuracy on unseen environments, alongside cross-backbone and cross-dataset generalization.
\end{itemize}

\section{Related Work}

\paragraph{Egocentric Hand--Object Interaction Generation.}
Recent advances in video generation have enabled the synthesis of egocentric HOI. Several approaches condition video generation on hand motion: HandsOnWorld~\cite{handsonworld} leverages camera-disentangled hand trajectories, while Hand2World~\cite{hand2world}, ManiVideo~\cite{pang2025manivideo}, and InterDyn~\cite{akkerman2025interdyn} synthesize interactions guided by hand or object motion. DWM~\cite{kim2026dexterous} and EgoSim~\cite{hao2026egosim} further incorporate 3D scene information, generating egocentric interactions conditioned on rendered scene views and supplied hand trajectories. In contrast, HandWorld~\cite{handworld} jointly generates egocentric video and hand actions using coupled diffusion transformers. Related approaches also explore motion-conditioned egocentric video generation~\cite{bai2026whole,playerone} and joint video and body-motion synthesis~\cite{egotwin}. However, existing methods either rely on prescribed future motion or focus on localized interactions without room-scale 3D grounding. Recent studies have shown that intermediate video diffusion features encode useful spatial and motion cues~\cite{vidihand,track4gen}. Building on this insight, \textit{EgoStage} leverages these representations to jointly generate scene-grounded egocentric video and 3D bimanual hand trajectories.

\paragraph{Scene-grounded Video Generation.}
Video generation methods have increasingly incorporated explicit 3D scene representations to maintain spatial consistency under camera motion. Camera-controlled approaches leverage geometric ray representations~\cite{he2025cameractrl}, while GEN3C~\cite{gen3c} and Voyager~\cite{huang2025voyager} use rendered 3D representations to guide generation. WorldMem~\cite{xiao2026worldmem} and VMem~\cite{li2025vmem} maintain spatial memories of previously observed views, while E3C~\cite{e3c} extends scene-grounded generation to egocentric video using an external 3D memory and body-motion control. Despite improving consistency across viewpoints, these approaches primarily model static environments without explicitly modeling interaction-induced scene changes. DWM~\cite{kim2026dexterous} and EgoSim~\cite{hao2026egosim} incorporate HOI via a render-then-edit paradigm, where a static scene is rendered along the camera trajectory and interactions are synthesized through video editing framed as inpainting. However, static RGB renderings become inconsistent with the evolving scene as objects are manipulated, requiring the model to overwrite outdated visual information. In contrast, \textit{EgoStage} renders only the static environment's geometry and semantics, providing view-aligned depth and semantic cues for spatial grounding while leaving moving objects, hand motion, and interaction-dependent appearance to the video generative model.

\paragraph{Egocentric Interaction Datasets.}
Existing datasets provide complementary supervision for egocentric action understanding and 3D hand--object interaction. EPIC-KITCHENS~\cite{epickitchens} captures unscripted activities in real kitchens, while VISOR~\cite{visor} and EPIC-Contact~\cite{epiccontact} provide object segmentation, hand--object relations, and contact annotations. HOI4D~\cite{hoi4d}, ARCTIC~\cite{arctic}, HOT3D~\cite{hot3d}, DexYCB~\cite{dexycb}, and GigaHands~\cite{gigahands} provide detailed 3D hand--object annotations, but primarily focus on localized manipulation or instrumented capture settings. EgoDex~\cite{hoque2026egodex} scales hand-motion annotations to diverse tabletop manipulation tasks. HD-EPIC~\cite{perrett2025hd} instead captures unscripted, room-scale cooking activities with reconstructed 3D kitchen environments and 6-DoF camera trajectories, but lacks dense 3D hand poses and contact annotations, with interacted-object masks available only at sparse interaction events. To address these limitations, we develop an automated annotation pipeline leveraging pretrained perception models~\cite{khirodkar2026sapiens2,potamias2025wilor,carion2026sam} to augment HD-EPIC with bimanual MANO~\cite{romero2022embodied} trajectories, interacted-object masks, and hand--object contact labels, resulting in \textit{EgoStage-Bench}, which supports scene-grounded egocentric HOI generation and evaluation.

\section{\textit{EgoStage}: Proposed Method}

\begin{figure*}[t]
\centering
\includegraphics[width=0.95\linewidth]{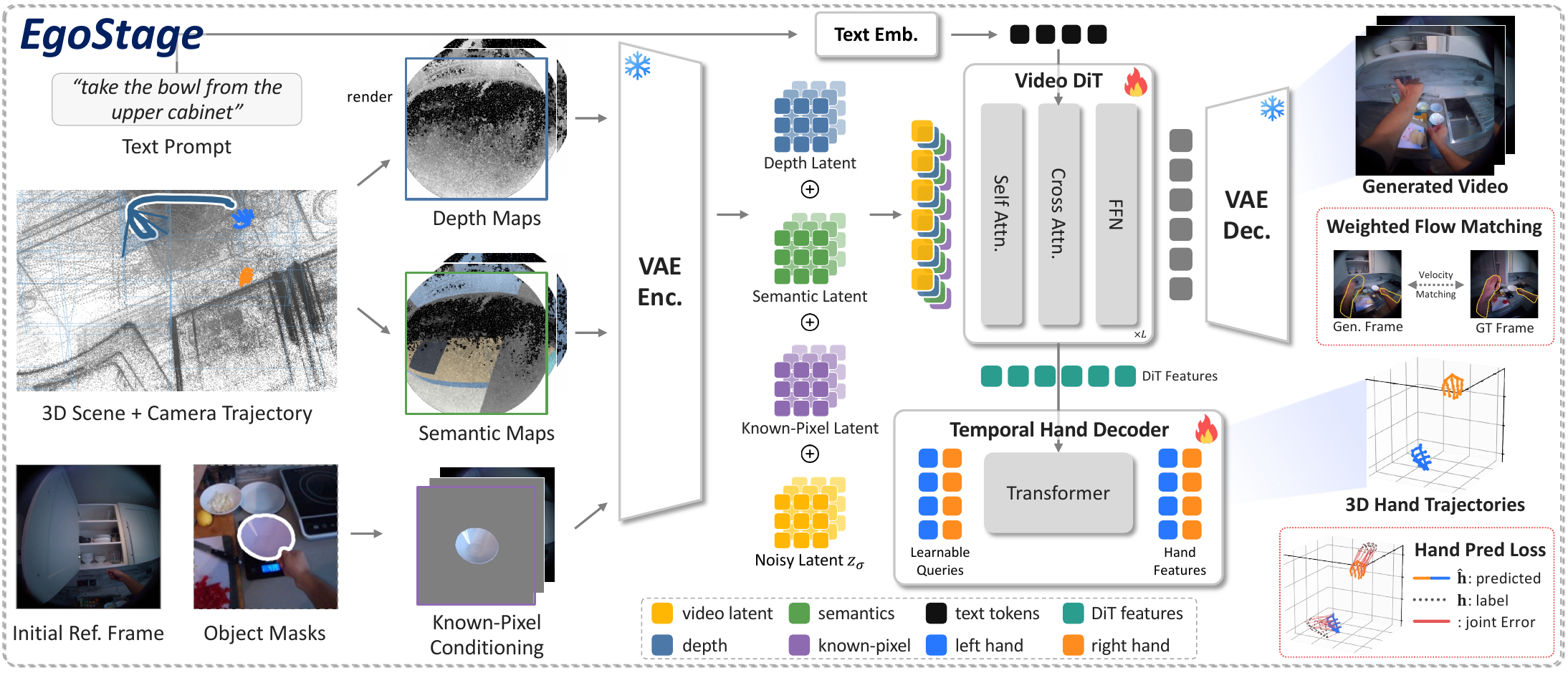}
\vspace{-4mm}
\caption{\textbf{Overview of \textit{EgoStage}.}
Given a coarse 3D scene, camera trajectory, initial reference frame, and text instruction, we construct view-aligned depth, semantic, and known-pixel conditioning signals. A scene-conditioned video diffusion model generates egocentric video, while a temporal hand decoder predicts 3D bimanual hand trajectories from intermediate diffusion features. Both components are jointly optimized using foreground-weighted flow matching and 3D hand supervision.}
\vspace{-3mm}
\label{fig:arch}
\end{figure*}

\paragraph{Overview.}
We address scene-grounded egocentric HOI generation, aiming to synthesize multi-fixture actions within a given 3D environment as depicted in~\cref{fig:arch}. Given a coarse 3D scene $\mathcal{S}$, a camera trajectory $\mathcal{P}=\{\mathbf{P}_t\}_{t=0}^{T}$, an initial reference frame $I_0$, and a text description $c$, our goal is to generate an egocentric video $\mathbf{X}=\{I_t\}_{t=0}^{T}$ and corresponding 3D bimanual hand trajectories $\mathbf{H}=\{\mathbf{h}_t\}_{t=0}^{T}$, without requiring future hand or object motion as input.

To address the challenges of spatially consistent interaction generation and dense interaction supervision, we first construct \textit{EgoStage-Bench}, augmenting HD-EPIC~\cite{perrett2025hd} with 3D hand trajectories, tracked object masks, and interaction labels aligned with camera poses (\cref{sec:data}). We then introduce \textit{EgoStage}, a scene-grounded diffusion framework that leverages geometric and semantic cues to jointly generate egocentric video and 3D bimanual hand motion (\cref{sec:model}).

%%%%%%%%%%%%%%%%%%%%%%%%%%%%%%%%%%%%%%%%%%%%%%%%%%%%%%%%%%%%%%%%%%%%%%%%%%%%%%%%%%%%
\begin{figure}[t]
\centering
\includegraphics[width=0.99\linewidth]{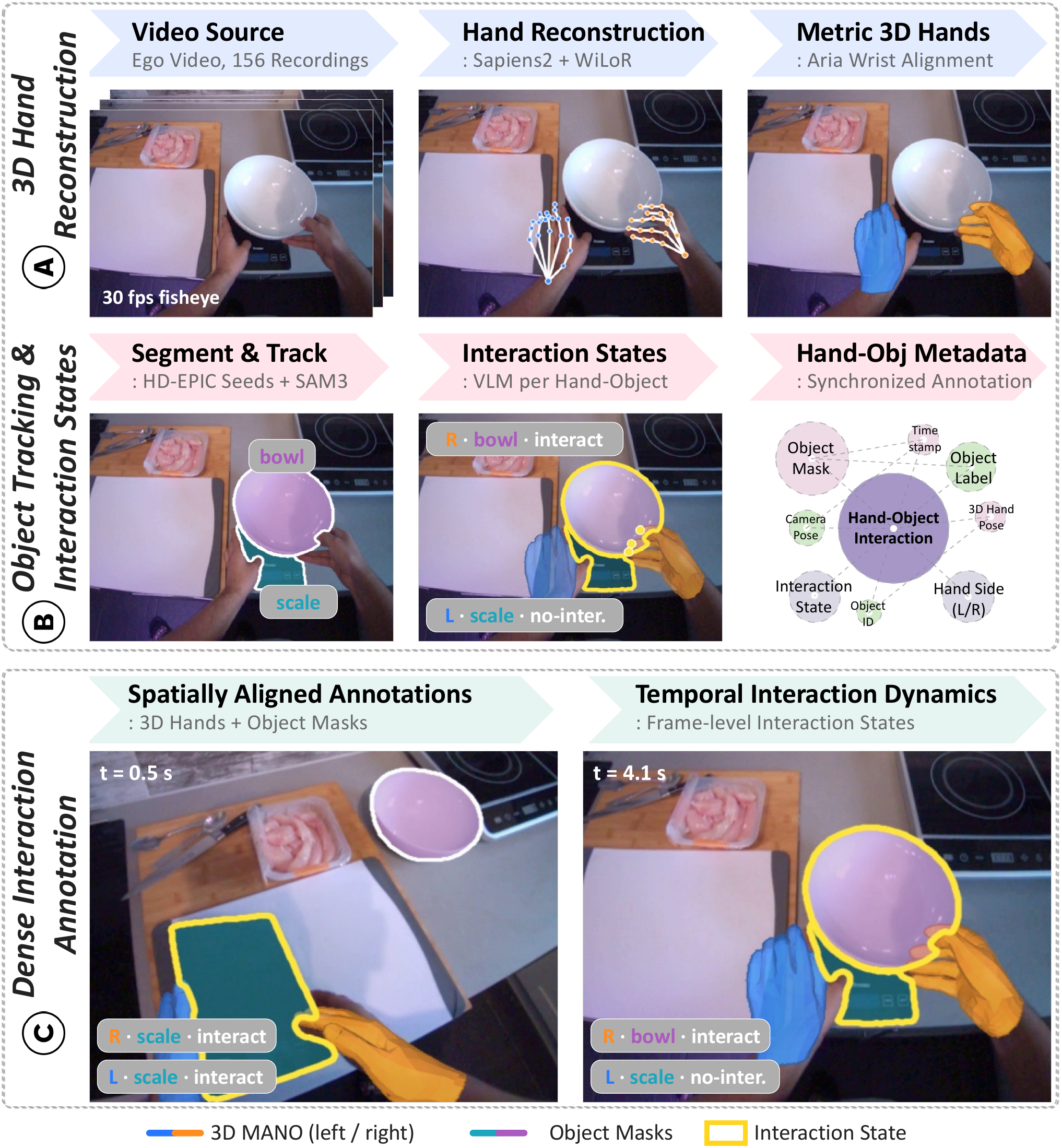}
\vspace{-1mm}
\caption{\textbf{Overview of dense interaction dataset construction.} (A) 3D bimanual hand reconstruction with metric alignment. (B) Object tracking, interaction labeling, and synchronized annotation metadata. (C) Examples of spatially aligned hand--object annotations and temporal interaction dynamics.}
\vspace{-3mm}
\label{fig:data_pipeline}
\end{figure}
%%%%%%%%%%%%%%%%%%%%%%%%%%%%%%%%%%%%%%%%%%%%%%%%%%%%%%%%%%%%%%%%%%%%%%%%%%%%%%%%%%%%

%%%%%%%%%%%%%%%%%%%%%%%%%%%%%%%%%%%%%%%%%%%%%%%%%%%%%%%%%%%%%%%%%%%%%%%%%%%%%%%%%%%%%
%%%%%%%%%%%%%%%%%%%%%%%%%%%%%%%%%%%%%%%%%%%%%%%%%%%%%%%%%%%%%%%%%%%%%%%%%%%%%%%%%%%%%

\subsection{Dense Interaction Dataset Construction}
\label{sec:data}

We develop an automated annotation pipeline to construct dense, temporally consistent hand--object interaction annotations from egocentric videos, as illustrated in~\cref{fig:data_pipeline}. We use recordings from HD-EPIC~\cite{perrett2025hd}, leveraging calibrated fisheye videos from Project Aria glasses~\cite{engel2023project}, camera poses, and semi-dense scene reconstructions. To establish spatially aligned supervision for scene-grounded interaction, our pipeline reconstructs metric 3D bimanual hand trajectories, tracks manipulated objects, and infers hand--object interaction states, providing complementary signals for motion supervision, object conditioning, and interaction status.

For 3D hand reconstruction, we localize and track both hands using a human pose estimation model~\cite{khirodkar2026sapiens2} and maintain their identities through temporal tracking. We rectify fisheye hand crops into virtual pinhole views before estimating MANO~\cite{romero2022embodied} pose $\boldsymbol{\theta}_{t,s}$ and shape $\boldsymbol{\beta}_{t,s}$ using WiLoR~\cite{potamias2025wilor}, where $s\in\{L,R\}$ denotes the left and right hands, respectively. We further refine the estimated poses through 2D keypoint reprojection and temporal consistency, retaining refinements that satisfy keypoint and silhouette consistency checks. For metric alignment, we anchor hands to Aria wrist locations and optimize their positions and orientations under calibrated fisheye reprojection, obtaining 21 joints $\mathbf{J}^{3D}_{t,s}\in\mathbb{R}^{21\times3}$ and corresponding 2D projections $\mathbf{J}^{2D}_{t,s}$. When metric alignment is unreliable, we retain the estimated hand poses and shapes while masking unreliable metric 3D positions.

For object-level interaction annotation, we obtain object candidates from existing sparse object-movement annotations~\cite{perrett2025hd} and additional detections guided by object categories and hand locations. We then use SAM3~\cite{carion2026sam} to track object masks $\mathbf{M}_{t,o}$ across frames while maintaining consistent object identities, where $t$ and $o$ indicate the frame index and tracked object, respectively. Next, we identify candidate hand--object pairs by 2D proximity and use a vision-language model~\cite{onejev2026} to estimate interaction labels $\gamma_{t,s,o}\in\{0,1\}$ from short temporal windows, where $1$ indicates an active interaction state and $0$ otherwise. Predictions are aggregated across neighboring windows to improve temporal consistency, while uncertain predictions are marked as invalid. All annotation streams are synchronized using the original recording timestamps and accompanied by validity masks to exclude unreliable predictions. \hyperref[sec:supp_data]{Supp.~A} provides further details on metadata construction and annotation validation.

\subsection{Scene-Grounded Video and Hand Generation}
\label{sec:model}
Building on the aforementioned dense interaction supervision, we develop \textit{EgoStage}, a unified framework for generating egocentric videos and 3D bimanual hand trajectories as illustrated in~\cref{fig:arch}. Given a coarse 3D scene $\mathcal{S}$, camera trajectory $\mathcal{P}$, initial frame $I_0$, and action description $c$, we formulate the generation process as:
%%%%%%%%%%%%%%%%%%%%%%%%%%%%%%%%%%%%%%%%%%%%%%%%%
\begin{equation}
(\hat{\mathbf{X}},\hat{\mathbf{H}})
=
\mathcal{G}_{\theta,\phi}
(\boldsymbol{\epsilon}\mid\mathcal{S},\mathcal{P},I_0,c),
\label{eq:joint_generation}
\end{equation}
%%%%%%%%%%%%%%%%%%%%%%%%%%%%%%%%%%%%%%%%%%%%%%%%%
where $\boldsymbol{\epsilon}$ denotes the sampled noise. \textit{EgoStage} comprises two coupled components: a scene-conditioned video diffusion transformer (DiT)~\cite{peebles2023scalable}, parameterized by $\theta$, which generates scene-grounded HOI videos $\hat{\mathbf{X}}$ in the specified environment, and a temporal hand decoder, parameterized by $\phi$, which predicts 3D hand motion $\hat{\mathbf{H}}$ from the diffusion representations.

\paragraph{Scene-Aligned Conditioning.}
To preserve spatial consistency under egocentric camera motion without constraining the dynamic appearance of manipulated objects, we leverage geometric and semantic cues from the static environment instead of static RGB scene renderings to ground video generation while allowing interaction-induced scene changes. Given the scene $\mathcal{S}$ and camera pose $\mathbf{P}_t$, we render:
%%%%%%%%%%%%%%%%%%%%%%%%%%%%%%%%%%%%%%%%%%%%%%%%%
\begin{equation}
(\mathbf{D}_t,\mathbf{A}_t)
=
\mathcal{R}(\mathcal{S},\mathbf{P}_t),
\quad t=0,\ldots,T,
\label{eq:scene_render}
\end{equation}
%%%%%%%%%%%%%%%%%%%%%%%%%%%%%%%%%%%%%%%%%%%%%%%%%
where $\mathbf{D}_t$ denotes depth rendered from the semi-dense scene point cloud and $\mathbf{A}_t$ denotes semantic labels rendered from the reconstructed 3D environment.

We adopt a pretrained video diffusion model~\cite{wan2025wan, videoxfun2026} that supports depth and known-pixel conditioning. Let $\mathcal{E}$ denote the frozen video VAE, which encodes the training video $\mathbf{X}$ into a clean latent representation $\mathbf{z}_0=\mathcal{E}(\mathbf{X})$. The rendered depth and semantic maps are encoded similarly as $\mathbf{z}_D=\mathcal{E}(\mathbf{D})$ and $\mathbf{z}_A=\mathcal{E}(\mathbf{A})$, respectively. We additionally define a binary known-pixel mask $K$ using the tracked object masks obtained from~\cref{sec:data}, and encode the masked RGB input as $\mathbf{z}_K=\mathcal{E}(\mathbf{X}\odot K)$ to provide object-specific appearance cues for video generation.

We then construct the scene-conditioned input by concatenating these latent representations channel-wise:
%%%%%%%%%%%%%%%%%%%%%%%%%%%%%%%%%%%%%%%%%%%%%%%%%
\begin{equation}
\mathbf{u}_{\sigma}
=
\operatorname{Concat}_{\mathrm{ch}}
(\mathbf{z}_{\sigma},\mathbf{z}_D,
K^\downarrow,\mathbf{z}_K,\mathbf{z}_A),
\label{eq:scene_condition}
\end{equation}
%%%%%%%%%%%%%%%%%%%%%%%%%%%%%%%%%%%%%%%%%%%%%%%%%
where $K^\downarrow$ denotes the known-pixel mask at latent resolution and $\mathbf{z}_{\sigma}$ is the noisy video latent. The semantic channels are introduced through zero-initialized patch-embedding weights, preserving the pretrained depth and known-pixel conditioning pathways.

\paragraph{Scene-Conditioned Video Generation.}
Given the scene-aligned conditioning signals, our video generator synthesizes egocentric observations that preserve spatial consistency under camera motion while capturing interaction-dependent appearance and motion. For training, we employ rectified flow to learn the conditional video distribution in the latent space. Starting from a clean video latent $\mathbf{z}_0$ and Gaussian noise $\boldsymbol{\epsilon}\sim\mathcal{N}(0,\mathbf{I})$, we construct an interpolated latent at noise level $\sigma\in[0,1]$:
%%%%%%%%%%%%%%%%%%%%%%%%%%%%%%%%%%%%%%%%%%%%%%%%%
\begin{equation}
\mathbf{z}_{\sigma}
=
(1-\sigma)\mathbf{z}_0
+\sigma\boldsymbol{\epsilon},
\qquad
\mathbf{v}^{*}
=
\boldsymbol{\epsilon}-\mathbf{z}_0.
\label{eq:flow_interpolation}
\end{equation}
%%%%%%%%%%%%%%%%%%%%%%%%%%%%%%%%%%%%%%%%%%%%%%%%%
The scene-conditioned DiT learns to approximate this target velocity using the concatenated latent representation $\mathbf{u}_{\sigma}$:
%%%%%%%%%%%%%%%%%%%%%%%%%%%%%%%%%%%%%%%%%%%%%%%%%
\begin{equation}
\mathbf{v}_{\theta}
=
f_{\theta}(\mathbf{u}_{\sigma},\sigma,c),
\label{eq:video_velocity}
\end{equation}
%%%%%%%%%%%%%%%%%%%%%%%%%%%%%%%%%%%%%%%%%%%%%%%%%
where the action description $c$ is incorporated through cross-attention and the reference frame provides appearance context through self-attention.

Since hands and forearms occupy only a small fraction of egocentric frames, uniform flow matching may underemphasize their appearance and motion. To address this, we employ a foreground-weighted flow-matching objective:
%%%%%%%%%%%%%%%%%%%%%%%%%%%%%%%%%%%%%%%%%%%%%%%%%
\begin{equation}
\begin{aligned}
&\mathcal{L}_{\mathrm{vid}}
=\mathbb{E}_{\mathbf{X},\boldsymbol{\epsilon},\sigma}
\left[
\left\langle
\omega\odot(\mathbf{v}_{\theta}-\mathbf{v}^{*})^2
\right\rangle
\right],\\
&\text{where} \quad \omega
=\frac{1+\lambda_{\mathrm{fg}}\tilde M}
{1+\lambda_{\mathrm{fg}}\langle\tilde M\rangle}.
\end{aligned}
\label{eq:video_loss}
\end{equation}
%%%%%%%%%%%%%%%%%%%%%%%%%%%%%%%%%%%%%%%%%%%%%%%%%
Here, $\tilde M$ denotes the hand and forearm masks downsampled to the latent resolution, $\lambda_{\mathrm{fg}}$ controls foreground emphasis, and $\langle\cdot\rangle$ denotes spatial-temporal averaging. This objective assigns greater weight to interaction regions while preserving the overall loss scale. The foreground masks are used only to weight the training objective and are not required during inference.

\paragraph{3D Bimanual Hand Generation.}
We decode 3D bimanual hand trajectories directly from intermediate video diffusion features, enabling video and hand predictions to share the same scene-conditioned interaction representations. Let $\mathbf{F}^{(\ell)}_{\sigma}$ denote the intermediate features at DiT layer $\ell$. We extract features from multiple DiT layers and normalize and project them into a common feature space:
%%%%%%%%%%%%%%%%%%%%%%%%%%%%%%%%%%%%%%%%%%%%%%%%%
\begin{equation}
\mathcal{F}_{\sigma}
=
\left\{
\mathcal{P}_{\ell}
\left(
\mathcal{N}_{\ell}
(\mathbf{F}^{(\ell)}_{\sigma})
\right)
\right\}_{\ell},
\label{eq:hand_features}
\end{equation}
%%%%%%%%%%%%%%%%%%%%%%%%%%%%%%%%%%%%%%%%%%%%%%%%%
where $\mathcal{N}_{\ell}$ denotes per-channel normalization and $\mathcal{P}_{\ell}$ denotes a learned feature projection.
To extract hand-specific representations, we define learned queries $\mathbf{q}_{t,s}(\sigma)$ indexed by frame $t$ and hand $s\in\{L,R\}$, conditioned on the diffusion noise level. Each query cross-attends to temporally corresponding video features:
%%%%%%%%%%%%%%%%%%%%%%%%%%%%%%%%%%%%%%%%%%%%%%%%%
\begin{equation}
\tilde{\mathbf{q}}_{t,s}
=
\operatorname{CrossAttn}_{\phi}
\left(
\mathbf{q}_{t,s}(\sigma),
\mathcal{F}_{\sigma}^{(t)}
\right),
\label{eq:hand_query}
\end{equation}
%%%%%%%%%%%%%%%%%%%%%%%%%%%%%%%%%%%%%%%%%%%%%%%%%
where $\mathcal{F}_{\sigma}^{(t)}$ denotes the video features temporally associated with frame $t$. A temporal transformer $\mathcal{T}_{\phi}$ then models dependencies across frames and between hands through self-attention, while cross-attention to the video features provides additional visual context:
%%%%%%%%%%%%%%%%%%%%%%%%%%%%%%%%%%%%%%%%%%%%%%%%%
\begin{equation}
\{\mathbf{r}_{t,s}\}_{t,s}
=
\mathcal{T}_{\phi}
\left(
\{\tilde{\mathbf{q}}_{t,s}\}_{t,s};
\mathcal{F}_{\sigma}
\right).
\label{eq:hand_temporal}
\end{equation}
%%%%%%%%%%%%%%%%%%%%%%%%%%%%%%%%%%%%%%%%%%%%%%%%%
The resulting representations $\mathbf{r}_{t,s}$ combine frame-specific visual evidence with temporal interaction context, enabling consistent bimanual hand prediction.

%%%%%%%%%%%%%%%%%%%%%%%%%%%%%%%%%%%%%%%%%%%%%%%%%%%%%%%%%%%%%%%%%%%%%%%%%%%%%%%%%%%%%%%%%%%%%%%%%%%
\begin{table*}[t!]
\centering
\caption{\textbf{Egocentric video generation on \textit{EgoStage-Bench} test clips.}
We compare baselines and \textit{EgoStage} on our test clips. Inference-time inputs $I_0$, Cam, and Obj denote the initial frame, camera trajectory, and known object pixels, respectively; 3D hand motion is either given or generated. We report full-frame PSNR, SSIM, and LPIPS, alongside hand-region PSNR, LPIPS, and CLIP$_{\rm hand}$. Evaluated under each method's native output setting, \textit{EgoStage} achieves the strongest overall video and hand-region results.}
\vspace{-3mm}
\label{tab:main}
\scriptsize
\setlength{\tabcolsep}{3pt}
\renewcommand{\arraystretch}{1.08}
\resizebox{0.85\textwidth}{!}{%
\begin{tabular}{l cccc ccc ccc}
\toprule
& \multicolumn{3}{c}{Inputs}
& \multicolumn{1}{c}{3D Hands}
& \multicolumn{3}{c}{Full Frame}
& \multicolumn{3}{c}{Hand Region} \\
\cmidrule(lr){2-4}
\cmidrule(lr){5-5}
\cmidrule(lr){6-8}
\cmidrule(l){9-11}
Method
& $I_0$ & Cam & Obj & Motion
& PSNR$\uparrow$ & SSIM$\uparrow$ & LPIPS$\downarrow$
& PSNR$\uparrow$ & LPIPS$\downarrow$
& CLIP$_{\rm hand}\uparrow$ \\
\hline

\rowcolor[HTML]{F2F2F2}
\multicolumn{11}{@{}l}{\textit{Rendered-scene HOI generation (render-then-edit)}} \\
EgoSim~\cite{hao2026egosim}
& \cmark & \cmark & \xmark & Given
& 15.13 & 0.595 & 0.509
& 13.97 & 0.407 & 0.802 \\
DWM-5B~\cite{kim2026dexterous}
& \cmark & \cmark & \xmark & Given
& 15.78 & 0.561 & 0.475
& 14.90 & 0.370 & 0.799 \\
DWM-14B~\cite{kim2026dexterous}
& \cmark & \cmark & \xmark & Given
& 15.83 & 0.564 & 0.477
& 14.83 & 0.362 & 0.798 \\

\hline
\rowcolor[HTML]{F2F2F2}
\multicolumn{11}{@{}l}{\textit{Hand--video generation without persistent 3D scene grounding}} \\
HandWorld~\cite{handworld}
& \cmark & \cmark & \xmark & Given
& 15.83 & 0.573 & 0.496
& 15.25 & 0.353 & 0.854 \\
HandWorld~\cite{handworld}
& \cmark & \xmark & \xmark & Gen.
& 15.90 & 0.578 & 0.497
& 15.06 & 0.368 & 0.845 \\

\hline
\rowcolor[HTML]{F2F2F2}
\multicolumn{11}{@{}l}{\textit{Vanilla video backbones}} \\
CogVideoX-5B~\cite{yang2025cogvideox}
& \cmark & \xmark & \xmark & --
& 15.44 & 0.589 & 0.524
& 14.19 & 0.418 & 0.832 \\
Wan2.2-5B~\cite{wan2025wan}
& \cmark & \xmark & \xmark & --
& 16.06 & 0.589 & 0.492
& 14.52 & 0.403 & 0.849 \\

\hline
\rowcolor[HTML]{F2F2F2}
\multicolumn{11}{@{}l}{\textit{Scene-grounded generation with our depth and semantic conditioning}} \\
\textit{EgoStage}-Wan2.2 (w/o Obj.)
& \cmark & \cmark & \xmark & Gen.
& \underline{19.23} & \underline{0.695} & \underline{0.341}
& 15.77 & 0.327 & \underline{0.857} \\

\textit{EgoStage}-CogVideoX
& \cmark & \cmark & \cmark & Gen.
& 18.52 & 0.686 & 0.385
& \underline{15.96} & \underline{0.322} & 0.852 \\

\textit{EgoStage}-Wan2.2
& \cmark & \cmark & \cmark & Gen.
& \textbf{20.58} & \textbf{0.726} & \textbf{0.295}
& \textbf{16.93} & \textbf{0.256} & \textbf{0.863} \\
\bottomrule
\end{tabular}%
}
\vspace{-3mm}
\end{table*}
%%%%%%%%%%%%%%%%%%%%%%%%%%%%%%%%%%%%%%%%%%%%%%%%%%%%%%%%%%%%%%%%%%%%%%%%%%%%%%%%%%%%%%%%%%%%%%%%%%%

For each frame $t$ and hand $s$, the decoder uses the temporally refined representation $\mathbf{r}_{t,s}$ to predict 2D joints $\hat{\mathbf{J}}^{2D}_{t,s}$, wrist-relative 3D joints $\hat{\mathbf{J}}^{rel}_{t,s}$, camera-frame wrist translation $\hat{\mathbf{w}}_{t,s}$, and hand-presence probability $\hat p_{t,s}$. The camera-frame 3D joints are reconstructed as:
%%%%%%%%%%%%%%%%%%%%%%%%%%%%%%%%%%%%%%%%%%%%%%%%%
\begin{equation}
\hat{\mathbf{J}}^{3D}_{t,s}
=
\hat{\mathbf{J}}^{rel}_{t,s}
+
\hat{\mathbf{w}}_{t,s}^{\top}.
\label{eq:hand_reconstruction}
\end{equation}
%%%%%%%%%%%%%%%%%%%%%%%%%%%%%%%%%%%%%%%%%%%%%%%%%

We normalize regression targets per hand and apply validity-masked smooth-$\ell_1$ losses to 2D joints, wrist-relative 3D joints, and wrist translation, along with binary cross-entropy for hand presence:
\begin{equation}
\mathcal{L}_{\mathrm{hand}} =
\mathcal{L}_{2D}+\mathcal{L}_{3D}+\mathcal{L}_{\mathrm{wr}}+\lambda_{\mathrm{vis}}\mathcal{L}_{\mathrm{vis}}.
\label{eq:hand_loss}
\end{equation}

\subsection{Joint Optimization and Training}
\label{sec:joint}
We jointly optimize both the video generator and temporal 3D hand decoder to learn visual dynamics and structured hand motion within a shared diffusion framework. The overall training objective is defined as:
%%%%%%%%%%%%%%%%%%%%%%%%%%%%%%%%%%%%%%%%%%%%%%%%%
\begin{equation}
\mathcal{L}
=
\mathcal{L}_{\mathrm{vid}}
+\lambda_{\mathrm{hand}}\mathcal{L}_{\mathrm{hand}}.
\label{eq:joint_loss}
\end{equation}
%%%%%%%%%%%%%%%%%%%%%%%%%%%%%%%%%%%%%%%%%%%%%%%%%

The hand loss backpropagates through shared DiT features, encouraging representations of both structured hand motion and visual appearance.

To stabilize joint optimization, we adopt a two-phase training strategy. First, we adapt the pretrained video backbone for scene-grounded interaction generation using geometric and semantic cues along with auxiliary hand-normal conditioning. We then freeze the adapted backbone and train the 3D hand decoder on intermediate diffusion features to learn structured hand motion. In the second phase, we remove the auxiliary hand-normal conditioning and jointly fine-tune both components using the video and hand prediction objectives, optionally incorporating object-conditioned generation through known-pixel inputs.

At inference, we generate egocentric videos through rectified-flow sampling and decode the corresponding 3D hand trajectories from the final denoising features, without requiring future hand motion as input. Further training and inference details are provided in~\hyperref[sec:supp_model]{Supp.~B}.

\section{Experiments and Results}
\label{sec:exp}

\paragraph{Dataset \& Implementation Details.}
We train \textit{EgoStage} on \textit{EgoStage-Bench}, our densely annotated extension of HD-EPIC~\cite{perrett2025hd}, using 9,025 clips from seven kitchens, and evaluate on 500 clips from two entirely unseen kitchens. Each clip contains 81 consecutive frames at 16\,fps in the native Aria fisheye view, centered on an annotated object movement. A substantial portion of clips involve interactions across multiple fixtures and significant camera rotations, capturing the spatial and interaction dynamics of real-world procedural activities. Scene-aligned depth and semantic conditioning signals are rendered from the reconstructed 3D environments along the recorded camera trajectories. Our framework builds upon Wan2.2-Fun-5B-Control~\cite{wan2025wan, videoxfun2026} and follows the two-phase training procedure described in~\cref{sec:joint}. At inference, we generate videos through rectified-flow sampling and decode 3D hand trajectories from the diffusion features.
Further implementation and dataset details are presented in~\hyperref[sec:supp_data]{Supp.~A} \&~\hyperref[sec:supp_model]{Supp.~B}.

\paragraph{Evaluation Metrics and Baselines.}
We evaluate video generation quality using PSNR, SSIM~\cite{wang2004image}, and LPIPS~\cite{zhang2018unreasonable}, both over the full frame and within annotated hand regions. We also compute CLIP score~\cite{radford2021learning} for the hand regions. To measure 3D hand generation accuracy, we report the mean per-joint position error and the wrist position error against our annotations, both averaged over all frames in camera coordinates (mm), for single-sample ($K=1$) and best-of-three ($K=3$) predictions.
We compare against three categories of methods: (i) render-then-edit approaches, EgoSim~\cite{hao2026egosim} (14B) and DWM~\cite{kim2026dexterous} (5B \& 14B), which generate interactions conditioned on rendered 3D scene views and prescribed future hand trajectories; (ii) joint hand--video generation with HandWorld~\cite{handworld} (10.6B), which supports both given and generated hand motion but lacks persistent 3D scene grounding; and (iii) vanilla video generation backbones, CogVideoX~\cite{yang2025cogvideox} and Wan2.2~\cite{wan2025wan}. All methods are evaluated within their respective native spatial and temporal output domains, following their original evaluation protocols. Further evaluation details are provided in~\hyperref[sec:supp_eval]{Supp.~C}, alongside additional results, ablation studies, and computational cost analysis in~\hyperref[sec:supp_quant]{Supp.~D}.

%%%%%%%%%%%%%%%%%%%%%%%%%%%%%%%%%%%%%%%%%%%%%%%%%%%%%%%%%%%%%%%%%%%%%%%%%%%%%%%%%%%%%%%%%%%%%%%%%%%
\begin{table}[t]
\centering
\caption{\textbf{3D hand trajectory generation.}
Joint and wrist position errors (mm) on \textit{EgoStage-Bench} and EgoDex. $K{=}1$ denotes a single sample; $K{=}3$ reports the best of three.}
\label{tab:hands}
\vspace{-3mm}
\footnotesize
\setlength{\tabcolsep}{4pt}
\renewcommand{\arraystretch}{0.97}
\begin{tabular*}{0.95\columnwidth}{@{\extracolsep{\fill}}lcccc@{}}
\toprule
 & \multicolumn{2}{c}{Joints $\downarrow$} & \multicolumn{2}{c}{Wrist $\downarrow$} \\
\cmidrule(lr){2-3}\cmidrule(l){4-5}
Method & $K{=}1$ & $K{=}3$ & $K{=}1$ & $K{=}3$ \\
\hline
\rowcolor[HTML]{F2F2F2}
\multicolumn{5}{@{}l}{\textit{\textbf{EgoStage-Bench}}} \\
Mean (hand pose) & 135.4 & -- & 110.2 & -- \\
Zero-Motion (copy $I_0$ hand pose) & 128.6 & -- & 110.2 & -- \\
HandWorld~\cite{handworld} & 169.4 & 160.7 & 149.1 & 138.4 \\
\textit{EgoStage} & \textbf{114.6} & \textbf{99.8} & \textbf{102.2} & \textbf{88.9} \\
\hline
\rowcolor[HTML]{F2F2F2}
\multicolumn{5}{@{}l}{\textit{\textbf{EgoDex}}~\cite{hoque2026egodex}} \\
HandWorld~\cite{handworld} & 85.8 & 76.5 & 74.7 & 65.8 \\
\textit{EgoStage} (zero-shot) & 89.6 & 77.9 & 71.7 & 57.8 \\
\textit{EgoStage} (fine-tuned) & \textbf{75.1} & \textbf{60.2} & \textbf{60.4} & \textbf{44.1} \\
\bottomrule
\end{tabular*}
\vspace{-3mm}
\end{table}
%%%%%%%%%%%%%%%%%%%%%%%%%%%%%%%%%%%%%%%%%%%%%%%%%%%%%%%%%%%%%%%%%%%%%%%%%%%%%%%%%%%%%%%%%%%%%%%%%%%

%%%%%%%%%%%%%%%%%%%%%%%%%%%%%%%%%%%%%%%%%%%%%%%%%%%%%%%%%%%%%%%%%%%%%%%%%%%%%%%%%%%%%%%%%%%%%%%%%%%
\begin{table}[t]
\centering
\caption{\textbf{Cross-dataset video generation.}
Zero-shot evaluation on EgoDex~\cite{hoque2026egodex} and DWM real-world~\cite{kim2026dexterous} under their respective evaluation protocols and method-specific conditioning.}
\label{tab:xdomain}
\vspace{-3mm}
\footnotesize
\setlength{\tabcolsep}{3pt}
\renewcommand{\arraystretch}{0.97}

\begin{subtable}{0.95\columnwidth}
\centering
\caption{Zero-shot evaluation on EgoDex~\cite{hoque2026egodex}}
\label{tab:xdomain_egodex}
\vspace{-1mm}
\begin{tabular*}{\linewidth}{@{\extracolsep{\fill}}lccc@{}}
\toprule
Method & PSNR $\uparrow$ & SSIM $\uparrow$ & LPIPS $\downarrow$ \\
\midrule
DWM~\cite{kim2026dexterous}
& 21.89 & 0.849 & 0.244 \\
\textit{EgoStage}
& \textbf{21.95} & \textbf{0.865} & \textbf{0.232} \\
\bottomrule
\end{tabular*}
\end{subtable}

\vspace{1mm}

\begin{subtable}{0.95\columnwidth}
\centering
\caption{Zero-shot evaluation on DWM real-world~\cite{kim2026dexterous}}
\label{tab:xdomain_dwm}
\vspace{-1mm}
\begin{tabular*}{\linewidth}{@{\extracolsep{\fill}}lccc@{}}
\toprule
Method & PSNR $\uparrow$ & SSIM $\uparrow$ & LPIPS $\downarrow$ \\
\midrule
EgoSim~\cite{hao2026egosim}
& 18.14 & 0.517 & 0.730 \\
HandWorld~\cite{handworld}
& 19.19 & 0.499 & 0.723 \\
\textit{EgoStage}
& \textbf{19.43} & \textbf{0.535} & \textbf{0.645} \\
\bottomrule
\end{tabular*}
\end{subtable}
\vspace{-3.5mm}
\end{table}
%%%%%%%%%%%%%%%%%%%%%%%%%%%%%%%%%%%%%%%%%%%%%%%%%%%%%%%%%%%%%%%%%%%%%%%%%%%%%%%%%%%%%%%%%%%%%%%%%%%

\subsection{Main Results}
\label{sec:main_results}

\paragraph{Egocentric HOI Video Generation.}
\cref{tab:main} presents quantitative comparisons on 500 test clips from two entirely unseen environments in \textit{EgoStage-Bench}. With no object-conditioning at inference time, \textit{EgoStage} achieves 19.23 PSNR, 0.695 SSIM, and 0.341 LPIPS using scene-aligned depth and semantic cues, substantially outperforming existing baselines without requiring future hand trajectories. With additional known object-pixel conditioning, performance improves to 20.58 PSNR, 0.726 SSIM, and 0.295 LPIPS, compared to 16.06 PSNR and 0.492 LPIPS for the vanilla Wan2.2 backbone~\cite{wan2025wan}. These gains extend to interaction regions, achieving 16.93 hand-region PSNR, 0.256 LPIPS, and 0.863 CLIP$_{\rm hand}$ similarity. Our conditioning strategy also generalizes to CogVideoX-5B~\cite{yang2025cogvideox}, improving full-frame PSNR from 15.44 to 18.52 and hand-region PSNR from 14.19 to 15.96. These results demonstrate the effectiveness of scene-grounded HOI generation across video backbones.

\paragraph{3D Hand Trajectory Generation.}
\cref{tab:hands} evaluates 3D bimanual hand generation using joint and wrist position errors. On \textit{EgoStage-Bench}, \textit{EgoStage} outperforms HandWorld~\cite{handworld}, reducing joint error from 169.4 to 114.6\,mm and wrist error from 149.1 to 102.2\,mm. It also outperforms the Mean Hand Pose and Zero-Motion baselines, which respectively predict the training-set mean hand pose and repeat the initial-frame hand pose throughout the sequence. Best-of-three sampling further reduces joint and wrist errors to 99.8\,mm and 88.9\,mm, respectively. On EgoDex~\cite{hoque2026egodex}, \textit{EgoStage} achieves competitive joint accuracy and lower wrist error than HandWorld in the zero-shot setting. Fine-tuning on 10K EgoDex clips further improves performance, with best-of-three joint and wrist errors reaching 60.2\,mm and 44.1\,mm, respectively. These results demonstrate the effectiveness of decoding structured 3D hand trajectories from video diffusion representations and their generalization across interaction datasets.

%%%%%%%%%%%%%%%%%%%%%%%%%%%%%%%%%%%%%%%%%%%%%%%%%%%%%%%%%%%%%%%%%%%%%%%%%%%%%%%%%%%%%%%%%%%%%%%%%%%
\begin{table}[t]
\centering
\captionsetup{skip=2pt}
\caption{\textbf{Effect of scene conditioning.}
Video quality as depth, semantics (Sem), and object conditioning (Obj) are added progressively to base Wan2.2-5B.}
\vspace{-1mm}
\label{tab:ladder}
\footnotesize
\setlength{\tabcolsep}{3pt}
\renewcommand{\arraystretch}{0.95}
\resizebox{0.85\columnwidth}{!}{%
\begin{tabular}{l ccc ccc}
\toprule
& \multicolumn{3}{c}{Conditioning}
& \multicolumn{2}{c}{Full Frame}
& Hand \\
\cmidrule(lr){2-4}
\cmidrule(lr){5-6}
\cmidrule(l){7-7}
Method & Depth & Sem & Obj
& PSNR $\uparrow$ & LPIPS $\downarrow$
& PSNR $\uparrow$ \\
\midrule
Wan2.2-5B~\cite{wan2025wan}
& \xmark & \xmark & \xmark
& 16.06 & 0.492 & 14.52 \\
\midrule
\multirow{3}{*}{\textit{EgoStage}}
& \cmark & \xmark & \xmark
& 18.37 & 0.366 & 15.56 \\
& \cmark & \cmark & \xmark
& 18.50 & 0.357 & 15.39 \\
& \cmark & \cmark & \cmark
& \textbf{20.27} & \textbf{0.290} & \textbf{16.91} \\
\bottomrule
\end{tabular}%
}
\vspace{-2mm}
\end{table}
%%%%%%%%%%%%%%%%%%%%%%%%%%%%%%%%%%%%%%%%%%%%%%%%%%%%%%%%%%%%%%%%%%%%%%%%%%%%%%%%%%%%%%%%%%%%%%%%%%%

%%%%%%%%%%%%%%%%%%%%%%%%%%%%%%%%%%%%%%%%%%%%%%%%%%%%%%%%%%%%%%%%%%%%%%%%%%%%%%%%%%%%%%%%%%%%%%%%%%%
\begin{figure}[t]
  \centering
  \includegraphics[width=0.95\columnwidth]{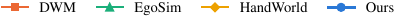}\\[1pt]
  \begin{subfigure}[t]{0.49\columnwidth}
    \centering
    \includegraphics[width=\linewidth]{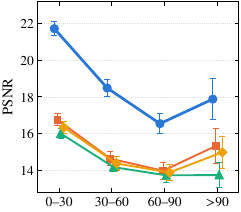}
    \label{fig:robust_camera}
  \end{subfigure}\hfill
  \begin{subfigure}[t]{0.49\columnwidth}
    \centering
    \includegraphics[width=\linewidth]{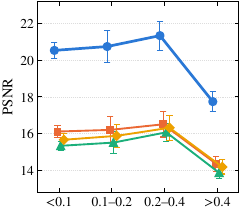}
    \label{fig:robust_object}
  \end{subfigure}
  \vspace{-7mm}
  \begin{flushleft}
    \hspace{0.8cm}\small{(a) Camera Rotation ($^\circ$)\hspace{0.9cm}(b) Object Displacement (m)}
  \end{flushleft}
  \vspace{-6pt}
  \vspace{-3mm}
  \caption{\textbf{Robustness to camera and object motion.}
  PSNR across (a) camera rotation and (b) object displacement for \textit{EgoStage} vs. baselines.}
  \vspace{-3.5mm}
\label{fig:robustness}
\end{figure}
%%%%%%%%%%%%%%%%%%%%%%%%%%%%%%%%%%%%%%%%%%%%%%%%%%%%%%%%%%%%%%%%%%%%%%%%%%%%%%%%%%%%%%%%%%%%%%%%%%%

%%%%%%%%%%%%%%%%%%%%%%%%%%%%%%%%%%%%%%%%%%%%%%%%%%%%%%%%%%%%%%%%%%%%%%%%%%%%%%%%%%%%%%%%%%%%%%%%%%%
\begin{figure*}[t]
    \centering
    \includegraphics[width=\textwidth]{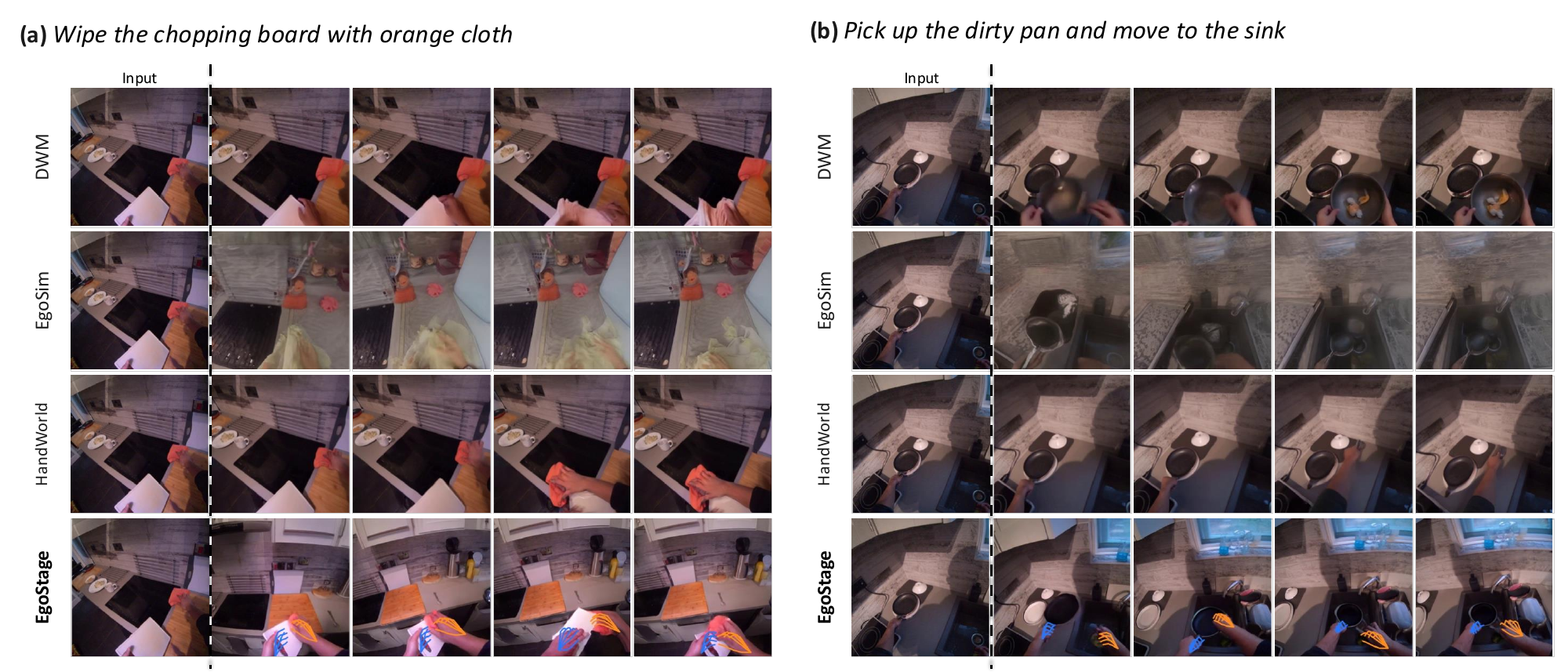}
    \vspace{-8mm}
\caption{\textbf{Qualitative comparison of egocentric HOI generation.}
\textit{EgoStage} vs. baselines on \textit{EgoStage-Bench}: (a) chopping-board wiping demonstrates hand--object grounding; (b) pan movement toward the sink demonstrates spatial consistency under camera motion.}
    \label{fig:qual_main}
    \vspace{-4mm}
\end{figure*}
%%%%%%%%%%%%%%%%%%%%%%%%%%%%%%%%%%%%%%%%%%%%%%%%%%%%%%%%%%%%%%%%%%%%%%%%%%%%%%%%%%%%%%%%%%%%%%%%%

\paragraph{Cross-Dataset Generalization.}
We further evaluate \textit{EgoStage} on EgoDex~\cite{hoque2026egodex} (randomly sampled 100 test set clips following EgoSim) and DWM's real-world benchmark~\cite{kim2026dexterous} (\cref{tab:xdomain}) to assess generalization beyond its training environments. These evaluations use depth-based scene grounding without semantic inputs, demonstrating the flexibility of our conditioning framework. In zero-shot evaluations, \textit{EgoStage} outperforms DWM on EgoDex~\cite{hoque2026egodex} and cross-domain EgoSim and HandWorld on DWM's real-world benchmark~\cite{kim2026dexterous} across all metrics, demonstrating strong cross-dataset generalization.

\subsection{Ablation Study}
\label{sec:ablation}

\paragraph{Effect of Scene Conditioning.}
\cref{tab:ladder} evaluates the contribution of our conditioning signals by progressively introducing depth, semantics, and known object pixels to train the base model for spatially grounded HOI video generation. Scene depth substantially improves video generation quality, demonstrating the importance of geometric grounding under egocentric camera motion. Semantic cues further improve full-frame quality, promoting spatial consistency across scene regions under changing viewpoints. Finally, known object-pixel conditioning enhances hand--object interaction fidelity and object appearance consistency, leading to additional improvements in generation quality.

%%%%%%%%%%%%%%%%%%%%%%%%%%%%%%%%%%%%%%%%%%%%%%%%%%%%%%%%%%%%%%%%%%%%%%%%%%%%%%%%%%%%%%%%%%%%%%%%%%%
\begin{figure}[t]
    \centering
    \includegraphics[width=\columnwidth]{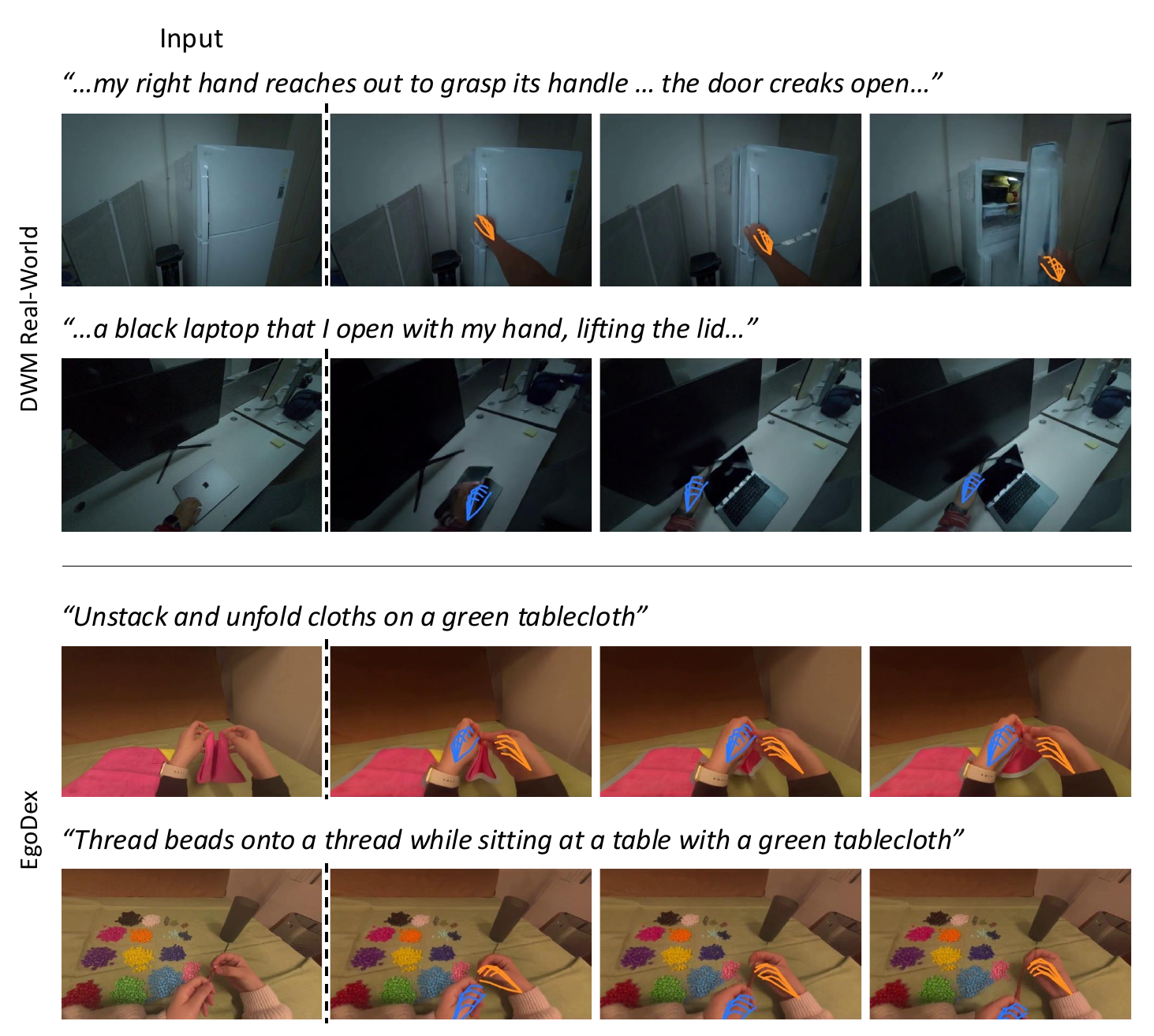}
    \vspace{-8mm}
    \caption{\textbf{Qualitative cross-dataset generalization.} \textit{EgoStage}'s zero-shot generation results on DWM real-world and EgoDex.}
    \label{fig:qual_xdomain}
    \vspace{-4mm}
\end{figure}
%%%%%%%%%%%%%%%%%%%%%%%%%%%%%%%%%%%%%%%%%%%%%%%%%%%%%%%%%%%%%%%%%%%%%%%%%%%%%%%%%%%%%%%%%%%%%%%%%%%

\paragraph{Robustness to Camera and Object Motion.}
We evaluate the robustness of \textit{EgoStage} under increasing camera rotation and object displacement (\cref{fig:robustness}) to demonstrate the importance of combining persistent 3D scene grounding with joint hand--video generation, particularly under conditions that challenge existing HOI generation paradigms. Across all motion ranges, \textit{EgoStage} outperforms baselines by 3--5 dB PSNR over the strongest baseline. EgoSim's point-cloud renderings leave gaps under large viewpoint changes, while DWM's static RGB renderings capture camera motion but not evolving object states. \textit{EgoStage} stays grounded through geometric and semantic cues along the sequence.

\subsection{Qualitative Results}
\cref{fig:qual_main} compares \textit{EgoStage} with baselines on two representative interactions from \textit{EgoStage-Bench}. In the chopping-board sequence, \textit{EgoStage} generates coherent hand--object manipulation with overlaid hand keypoints, maintaining consistent contact during wiping. In contrast, DWM struggles with interaction-induced changes, while EgoSim exhibits severe visual degradation and loss of scene coherence.
In the pan-manipulation sequence, \textit{EgoStage} captures hand--object interactions under substantial camera motion, revealing a sink outside the initial field of view, whereas HandWorld struggles with spatial consistency. These comparisons highlight the importance of joint hand--video generation with persistent 3D scene grounding. \cref{fig:qual_xdomain} further shows zero-shot generations on the DWM real-world and EgoDex benchmarks, including opening a fridge door, opening a laptop, and tabletop interactions. Failure cases and limitations are discussed in~\hyperref[sec:supp_qual]{Supp.~E}.

\section{Conclusion}
We present \textit{EgoStage}, a scene-grounded diffusion framework that jointly generates egocentric video and 3D bimanual hand trajectories. Geometric and semantic scene cues preserve spatial grounding while allowing interaction-induced visual changes. Our experiments demonstrate improved video fidelity and 3D hand accuracy, robustness to camera and object motion, and generalization across backbones and datasets, advancing scene-grounded HOI generation toward multi-fixture procedural activities.

% \clearpage

{
    \small
    \bibliographystyle{ieeenat_fullname}
    \bibliography{main}

@String(CVPR= {IEEE Conf. Comput. Vis. Pattern Recog.})

@String(ICCV= {Int. Conf. Comput. Vis.})

@String(ECCV= {Eur. Conf. Comput. Vis.})

@String(TOG= {ACM Trans. Graph.})

@String(CVPR  = {CVPR})

@String(ICCV  = {ICCV})

@String(ECCV  = {ECCV})

@String(TOG   = {ACM TOG})

@article{lin2025depth,
  title={Depth anything 3: Recovering the visual space from any views},
  author={Lin, Haotong and Chen, Sili and Liew, Junhao and Chen, Donny Y and Li, Zhenyu and Shi, Guang and Feng, Jiashi and Kang, Bingyi},
  journal={arXiv preprint arXiv:2511.10647},
  year={2025}
}

@article{engel2023project,
  title={Project aria: A new tool for egocentric multi-modal ai research},
  author={Engel, Jakob and Somasundaram, Kiran and Goesele, Michael and Sun, Albert and Gamino, Alexander and Turner, Andrew and Talattof, Arjang and Yuan, Arnie and Souti, Bilal and Meredith, Brighid and others},
  journal={arXiv preprint arXiv:2308.13561},
  year={2023}
}

@article{kingma2014adam,
  title={Adam: A method for stochastic optimization},
  author={Kingma, Diederik P and Ba, Jimmy},
  journal={arXiv preprint arXiv:1412.6980},
  year={2014}
}

@article{xiao2026worldmem,
  title={Worldmem: Long-term consistent world simulation with memory},
  author={Xiao, Zeqi and Lan, Yushi and Zhou, Yifan and Ouyang, Wenqi and Yang, Shuai and Zeng, Yanhong and Pan, Xingang},
  journal={Advances in Neural Information Processing Systems},
  volume={38},
  pages={49632--49652},
  year={2026}
}

@inproceedings{li2025vmem,
  title={Vmem: Consistent interactive video scene generation with surfel-indexed view memory},
  author={Li, Runjia and Torr, Philip and Vedaldi, Andrea and Jakab, Tomas},
  booktitle={2025 IEEE/CVF International Conference on Computer Vision (ICCV)},
  pages={25690--25699},
  year={2025},
  organization={IEEE}
}

@inproceedings{hao2026egosim,
  title={Egosim: Egocentric world simulator for embodied interaction generation},
  author={Hao, Jinkun and Jia, Mingda and Wang, Ruiyan and Liu, Xihui and Yi, Ran and Ma, Lizhuang and Pang, Jiangmiao and Xu, Xudong},
  booktitle={European Conference on Computer Vision},
  pages={598--614},
  year={2026},
  organization={Springer}
}

@inproceedings{kim2026dexterous,
  title={Dexterous world models},
  author={Kim, Byungjun and Kim, Taeksoo and Lee, Junyoung and Joo, Hanbyul},
  booktitle={Proceedings of the IEEE/CVF Conference on Computer Vision and Pattern Recognition},
  pages={29663--29673},
  year={2026}
}

@inproceedings{pang2025manivideo,
  title={Manivideo: Generating hand-object manipulation video with dexterous and generalizable grasping},
  author={Pang, Youxin and Shao, Ruizhi and Zhang, Jiajun and Tu, Hanzhang and Liu, Yun and Zhou, Boyao and Zhang, Hongwen and Liu, Yebin},
  booktitle={2025 IEEE/CVF Conference on Computer Vision and Pattern Recognition (CVPR)},
  pages={12209--12219},
  year={2025},
  organization={IEEE}
}

@inproceedings{akkerman2025interdyn,
  title={Interdyn: Controllable interactive dynamics with video diffusion models},
  author={Akkerman, Rick and Feng, Haiwen and Black, Michael J and Tzionas, Dimitrios and Abrevaya, Victoria Fern{\'a}ndez},
  booktitle={2025 IEEE/CVF Conference on Computer Vision and Pattern Recognition (CVPR)},
  pages={12467--12479},
  year={2025},
  organization={IEEE}
}

@inproceedings{potamias2025wilor,
  title={Wilor: End-to-end 3d hand localization and reconstruction in-the-wild},
  author={Potamias, Rolandos Alexandros and Zhang, Jinglei and Deng, Jiankang and Zafeiriou, Stefanos},
  booktitle={2025 IEEE/CVF Conference on Computer Vision and Pattern Recognition (CVPR)},
  pages={12242--12254},
  year={2025},
  organization={IEEE}
}

@inproceedings{carion2026sam,
  title={Sam 3: Segment anything with concepts},
  author={Carion, Nicolas and Gustafson, Laura and Hu, Yuan-Ting and Debnath, Shoubhik and Hu, Ronghang and Suris Coll-Vinent, Didac and Ryali, Chaitanya and Alwala, Kalyan Vasudev and Khedr, Haitham and Huang, Andrew and others},
  booktitle={International conference on learning representations},
  volume={2026},
  pages={138846--138923},
  year={2026}
}

@misc{onejev2026,
  title        = {{OneJev}: A Multimodal System One Decision Model},
  author       = {{OmniJev Team}},
  year         = {2026},
  howpublished = {\url{https://github.com/OmniJev/OneJev}}
}

@misc{videoxfun2026,
  author       = {{aigc-apps}},
  title        = {{VideoX-Fun}: A Video Generation Pipeline for Diffusion Transformer},
  year         = {2026},
  publisher    = {GitHub},
  url          = {https://github.com/aigc-apps/VideoX-Fun}
}

@article{huang2025voyager,
  title={Voyager: Long-range and world-consistent video diffusion for explorable 3d scene generation},
  author={Huang, Tianyu and Zheng, Wangguandong and Wang, Tengfei and Liu, Yuhao and Wang, Zhenwei and Wu, Junta and Jiang, Jie and Li, Hui and Lau, Rynson and Zuo, Wangmeng and others},
  journal={ACM Transactions on Graphics (TOG)},
  volume={44},
  number={6},
  pages={1--15},
  year={2025},
  publisher={ACM, New York, NY, USA}
}

@inproceedings{playerone,
  title     = {PlayerOne: Egocentric World Simulator},
  author    = {Tu, Yuanpeng and Luo, Hao and Chen, Xi and Bai, Xiang and Wang, Fan and Zhao, Hengshuang},
  booktitle = {Advances in Neural Information Processing Systems},
  volume    = {38},
  year      = {2025},
  url       = {https://arxiv.org/abs/2506.09995}
}

@inproceedings{egotwin,
  title     = {EgoTwin: Dreaming Body and View in First Person},
  author    = {Xiu, Jingqiao and Hong, Fangzhou and Li, Yicong and Li, Mengze and Wang, Wentao and Han, Sirui and Pan, Liang and Liu, Ziwei},
  booktitle = {International Conference on Learning Representations},
  year      = {2026},
  url       = {https://arxiv.org/abs/2508.13013}
}

@misc{vidihand,
  title         = {The Surprising Effectiveness of Video Diffusion Models for Hand Motion Reconstruction},
  author        = {Wang, Yuxi and Jin, Chengkai and Liu, Yufei and Ouyang, Wenqi and Wei, Tianyi and Zeng, Zhiwei and Huang, Siyuan and Shen, Zhiqi and Pan, Xingang},
  year          = {2026},
  eprint        = {2606.30308},
  archivePrefix = {arXiv},
  primaryClass  = {cs.CV}
}

@inproceedings{track4gen,
  title     = {Track4Gen: Teaching Video Diffusion Models to Track Points Improves Video Generation},
  author    = {Jeong, Hyeonho and Huang, Chun-Hao P. and Ye, Jong Chul and Mitra, Niloy J. and Ceylan, Duygu},
  booktitle = {Proceedings of the IEEE/CVF Conference on Computer Vision and Pattern Recognition},
  pages     = {7276--7287},
  year      = {2025}
}

@inproceedings{he2025cameractrl,
  title={Cameractrl: Enabling camera control for video diffusion models},
  author={He, Hao and Xu, Yinghao and Guo, Yuwei and Wetzstein, Gordon and Dai, Bo and Li, Hongsheng and Yang, Ceyuan},
  booktitle={International Conference on Learning Representations},
  volume={2025},
  pages={100433--100464},
  year={2025}
}

@inproceedings{epickitchens,
  title     = {Scaling Egocentric Vision: The EPIC-KITCHENS Dataset},
  author    = {Damen, Dima and Doughty, Hazel and Farinella, Giovanni Maria and Fidler, Sanja and Furnari, Antonino and Kazakos, Evangelos and Moltisanti, Davide and Munro, Jonathan and Perrett, Toby and Price, Will and Wray, Michael},
  booktitle = {European Conference on Computer Vision (ECCV)},
  year      = {2018}
}

@inproceedings{visor,
  title     = {EPIC-KITCHENS VISOR Benchmark: VIdeo Segmentations and Object Relations},
  author    = {Darkhalil, Ahmad and Shan, Dandan and Zhu, Bin and Ma, Jian and Kar, Amlan and Higgins, Richard and Fidler, Sanja and Fouhey, David and Damen, Dima},
  booktitle = {Advances in Neural Information Processing Systems (NeurIPS), Datasets and Benchmarks Track},
  year      = {2022}
}

@inproceedings{epiccontact,
  title     = {Towards in-the-wild Egocentric 3D Hand-Object Pose Estimation},
  author    = {Bansal, Siddhant and Zhu, Zhifan and Tripathi, Shashank and Zhao, Jiahe and Black, Michael J. and Damen, Dima},
  booktitle = {European Conference on Computer Vision (ECCV)},
  year      = {2026}
}

@inproceedings{hoi4d,
  title     = {HOI4D: A 4D Egocentric Dataset for Category-Level Human-Object Interaction},
  author    = {Liu, Yunze and Liu, Yun and Jiang, Che and Lyu, Kangbo and Wan, Weikang and Shen, Hao and Liang, Boqiang and Fu, Zhoujie and Wang, He and Yi, Li},
  booktitle = {Proceedings of the IEEE/CVF Conference on Computer Vision and Pattern Recognition},
  pages     = {21013--21022},
  year      = {2022}
}

@inproceedings{arctic,
  title     = {ARCTIC: A Dataset for Dexterous Bimanual Hand-Object Manipulation},
  author    = {Fan, Zicong and Taheri, Omid and Tzionas, Dimitrios and Kocabas, Muhammed and Kaufmann, Manuel and Black, Michael J. and Hilliges, Otmar},
  booktitle = {Proceedings of the IEEE/CVF Conference on Computer Vision and Pattern Recognition},
  pages     = {12943--12954},
  year      = {2023}
}

@inproceedings{hot3d,
  title     = {HOT3D: Hand and Object Tracking in 3D from Egocentric Multi-View Videos},
  author    = {Banerjee, Prithviraj and Shkodrani, Sindi and Moulon, Pierre and Hampali, Shreyas and Han, Shangchen and Zhang, Fan and Zhang, Linguang and Fountain, Jade and Miller, Edward and Basol, Selen and Newcombe, Richard and Wang, Robert and Engel, Jakob Julian and Hodan, Tomas},
  booktitle = {Proceedings of the IEEE/CVF Conference on Computer Vision and Pattern Recognition},
  pages     = {7061--7071},
  year      = {2025}
}

@inproceedings{dexycb,
  title     = {DexYCB: A Benchmark for Capturing Hand Grasping of Objects},
  author    = {Chao, Yu-Wei and Yang, Wei and Xiang, Yu and Molchanov, Pavlo and Handa, Ankur and Tremblay, Jonathan and Narang, Yashraj S. and Van Wyk, Karl and Iqbal, Umar and Birchfield, Stan and Kautz, Jan and Fox, Dieter},
  booktitle = {Proceedings of the IEEE/CVF Conference on Computer Vision and Pattern Recognition},
  pages     = {9044--9053},
  year      = {2021}
}

@inproceedings{gigahands,
  title     = {GigaHands: A Massive Annotated Dataset of Bimanual Hand Activities},
  author    = {Fu, Rao and Zhang, Dingxi and Jiang, Alex and Fu, Wanjia and Funk, Austin and Ritchie, Daniel and Sridhar, Srinath},
  booktitle = {Proceedings of the IEEE/CVF Conference on Computer Vision and Pattern Recognition},
  pages     = {17461--17474},
  year      = {2025}
}

@inproceedings{zhang2018unreasonable,
  title={The unreasonable effectiveness of deep features as a perceptual metric},
  author={Zhang, Richard and Isola, Phillip and Efros, Alexei A and Shechtman, Eli and Wang, Oliver},
  booktitle={2018 IEEE/CVF conference on computer vision and pattern recognition},
  pages={586--595},
  year={2018},
  organization={IEEE}
}

@article{wang2004image,
  title={Image quality assessment: from error visibility to structural similarity},
  author={Wang, Zhou and Bovik, Alan C and Sheikh, Hamid R and Simoncelli, Eero P},
  journal={IEEE transactions on image processing},
  volume={13},
  number={4},
  pages={600--612},
  year={2004},
  publisher={IEEE}
}

@article{radford2021learning,
  title={Learning transferable visual models from natural language supervision},
  author={Radford, A},
  journal={arXiv preprint arXiv:2103.00020},
  year={2021}
}

@article{cannella2006prompting,
  author  = {Cannella-Malone, Helen and Sigafoos, Jeff and O'Reilly, Mark and de la Cruz, Berenice and Edrisinha, Chaturi and Lancioni, Giulio E.},
  title   = {Comparing Video Prompting to Video Modeling for Teaching Daily Living Skills to Six Adults with Developmental Disabilities},
  journal = {Education and Training in Developmental Disabilities},
  volume  = {41},
  number  = {4},
  pages   = {344--356},
  year    = {2006},
  doi     = {10.1177/215416470604100404}
}

@article{mechling2008cooking,
  author  = {Mechling, Linda C. and Gustafson, Melissa R.},
  title   = {Comparison of Static Picture and Video Prompting on the Performance of Cooking-Related Tasks by Students with Autism},
  journal = {Journal of Special Education Technology},
  volume  = {23},
  number  = {3},
  pages   = {31--45},
  year    = {2008},
  doi     = {10.1177/016264340802300304}
}

@article{mcmahon2016arID,
  author  = {McMahon, Don D. and Cihak, David F. and Wright, Rachel E. and Bell, Sherry Mee},
  title   = {Augmented Reality for Teaching Science Vocabulary to Postsecondary Education Students With Intellectual Disabilities and Autism},
  journal = {Journal of Research on Technology in Education},
  volume  = {48},
  number  = {1},
  pages   = {38--56},
  year    = {2016},
  doi     = {10.1080/15391523.2015.1103149}
}

@inproceedings{handworld,
  title     = {HandWorld: Hand-Centric Unified Video Action Generation},
  author    = {Sun, Zhihao and Du, Zhiying and Yang, Xitong and Wu, Zuxuan},
  booktitle = {Proceedings of the IEEE/CVF Conference on Computer Vision and Pattern Recognition (CVPR)},
  pages     = {15976--15985},
  year      = {2026}
}

@misc{handsonworld,
  title         = {HandsOnWorld: Unconstrained Egocentric Video Generation with Camera-Disentangled Hand Control},
  author        = {Chen, Yushuo and Shi, Xiaoyu and Wu, Xiaoshi and Wang, Xintao and Wan, Pengfei and Liu, Yebin},
  year          = {2026},
  eprint        = {2607.02075},
  archivePrefix = {arXiv},
  primaryClass  = {cs.CV}
}

@misc{hand2world,
  title         = {Hand2World: Autoregressive Egocentric Interaction Generation via Free-Space Hand Gestures},
  author        = {Wang, Yuxi and Ouyang, Wenqi and Wei, Tianyi and Dong, Yi and Shen, Zhiqi and Pan, Xingang},
  year          = {2026},
  eprint        = {2602.09600},
  archivePrefix = {arXiv},
  primaryClass  = {cs.CV}
}

@misc{e3c,
  title         = {{E$^3$C}: Video Generation with 3D Environmental Memory and Ego-Exo Human Pose Control},
  author        = {Gu, Qiao and Ma, Lingni and Harley, Adam W. and Newcombe, Richard and Shkurti, Florian and Straub, Julian},
  year          = {2026},
  eprint        = {2605.26316},
  archivePrefix = {arXiv},
  primaryClass  = {cs.CV}
}

@inproceedings{gen3c,
  title     = {GEN3C: 3D-Informed World-Consistent Video Generation with Precise Camera Control},
  author    = {Ren, Xuanchi and Shen, Tianchang and Huang, Jiahui and Ling, Huan and Lu, Yifan and Nimier-David, Merlin and M{\"u}ller, Thomas and Keller, Alexander and Fidler, Sanja and Gao, Jun},
  booktitle = {Proceedings of the IEEE/CVF Conference on Computer Vision and Pattern Recognition (CVPR)},
  pages     = {6121--6132},
  year      = {2025},
  doi       = {10.1109/CVPR52734.2025.00574}
}

@article{bai2026whole,
  title={Whole-body conditioned egocentric video prediction},
  author={Bai, Yutong and Tran, Danny and Bar, Amir and LeCun, Yann and Darrell, Trevor and Malik, Jitendra},
  journal={Advances in Neural Information Processing Systems},
  volume={38},
  pages={164375--164418},
  year={2026}
}

@inproceedings{hoque2026egodex,
  title={Egodex: Learning dexterous manipulation from large-scale egocentric video},
  author={Hoque, Ryan and Huang, Peide and Yoon, David and Zhang, Jian and others},
  booktitle={International Conference on Learning Representations},
  volume={2026},
  pages={4218--4237},
  year={2026}
}

@inproceedings{perrett2025hd,
  title={Hd-epic: A highly-detailed egocentric video dataset},
  author={Perrett, Toby and Darkhalil, Ahmad and Sinha, Saptarshi and Emara, Omar and Pollard, Sam and Parida, Kranti Kumar and Liu, Kaiting and Gatti, Prajwal and Bansal, Siddhant and Flanagan, Kevin and others},
  booktitle={2025 IEEE/CVF Conference on Computer Vision and Pattern Recognition (CVPR)},
  pages={23901--23913},
  year={2025},
  organization={IEEE}
}

@article{romero2022embodied,
  title={Embodied hands: Modeling and capturing hands and bodies together},
  author={Romero, Javier and Tzionas, Dimitrios and Black, Michael J},
  journal={arXiv preprint arXiv:2201.02610},
  year={2022}
}

@inproceedings{yang2025cogvideox,
  title={Cogvideox: Text-to-video diffusion models with an expert transformer},
  author={Yang, Zhuoyi and Teng, Jiayan and Zheng, Wendi and Ding, Ming and Huang, Shiyu and Xu, Jiazheng and Yang, Yuanming and Hong, Wenyi and Zhang, Xiaohan and Feng, Guanyu and others},
  booktitle={International Conference on Learning Representations},
  volume={2025},
  pages={83048--83077},
  year={2025}
}

@article{wan2025wan,
  title={Wan: Open and advanced large-scale video generative models},
  author={Wan, Team and Wang, Ang and Ai, Baole and Wen, Bin and Mao, Chaojie and Xie, Chen-Wei and Chen, Di and Yu, Feiwu and Zhao, Haiming and Yang, Jianxiao and others},
  journal={arXiv preprint arXiv:2503.20314},
  year={2025}
}

@inproceedings{khirodkar2026sapiens2,
  title={Sapiens2},
  author={Khirodkar, Rawal and Wen, He and Martinez, Julieta and Dong, Yuan and Su, Zhaoen and Saito, Shunsuke},
  booktitle={International Conference on Learning Representations},
  volume={2026},
  pages={58484--58507},
  year={2026}
}

@inproceedings{ego4d,
  title     = {Ego4D: Around the World in 3,000 Hours of Egocentric Video},
  author    = {Grauman, Kristen and Westbury, Andrew and Byrne, Eugene and Chavis, Zachary and Furnari, Antonino and Girdhar, Rohit and Hamburger, Jackson and Jiang, Hao and Liu, Miao and Liu, Xingyu and others},
  booktitle = {Proceedings of the IEEE/CVF Conference on Computer Vision and Pattern Recognition (CVPR)},
  pages     = {18995--19012},
  year      = {2022},
  doi       = {10.1109/CVPR52688.2022.01842}
}

@inproceedings{egoexo4d,
  title     = {Ego-Exo4D: Understanding Skilled Human Activity from First- and Third-Person Perspectives},
  author    = {Grauman, Kristen and Westbury, Andrew and Torresani, Lorenzo and Kitani, Kris and Malik, Jitendra and Afouras, Triantafyllos and Ashutosh, Kumar and Baiyya, Vijay and Bansal, Siddhant and Boote, Bikram and others},
  booktitle = {Proceedings of the IEEE/CVF Conference on Computer Vision and Pattern Recognition (CVPR)},
  pages     = {19383--19400},
  year      = {2024},
  doi       = {10.1109/CVPR52733.2024.01834}
}

@inproceedings{egomimic,
  title     = {EgoMimic: Scaling Imitation Learning via Egocentric Video},
  author    = {Kareer, Simar and Patel, Dhruv and Punamiya, Ryan and Mathur, Pranay and Cheng, Shuo and Wang, Chen and Hoffman, Judy and Xu, Danfei},
  booktitle = {Proceedings of the IEEE International Conference on Robotics and Automation (ICRA)},
  pages     = {13226--13233},
  year      = {2025},
  doi       = {10.1109/ICRA55743.2025.11127989}
}

@inproceedings{liu2026egoengine,
  title     = {EgoEngine: From Egocentric Human Videos to High-Fidelity Dexterous Robot Demonstrations},
  author    = {Liu, Yangcen and Cheng, Shuo and Yin, Xinchen and Shin, Woo Chul and Cueva, Alfred and Yang, Yiran and Chen, Zhenyang and Zhang, Chuye and Xu, Danfei},
  booktitle = {Conference on Robot Learning (CoRL)},
  year      = {2026},
  url       = {https://arxiv.org/abs/2606.12604}
}

@article{xu2026pro2assist,
  title   = {{Pro$^2$Assist}: Continuous Step-Aware Proactive Assistance with Multimodal Egocentric Perception for Long-Horizon Procedural Tasks},
  author  = {Xu, Lilin and Yang, Bufang and Jiang, Siyang and Liu, Kaiwei and Hou, Kaiyuan and Fan, Yuang and Chen, Hongkai and Yan, Zhenyu and Jiang, Xiaofan},
  journal = {Proceedings of the ACM on Interactive, Mobile, Wearable and Ubiquitous Technologies},
  volume  = {10},
  number  = {3},
  pages   = {178},
  year    = {2026},
  doi     = {10.1145/3832022}
}

@inproceedings{peebles2023scalable,
  title={Scalable diffusion models with transformers},
  author={Peebles, William and Xie, Saining},
  booktitle={2023 IEEE/CVF International Conference on Computer Vision (ICCV)},
  pages={4172--4182},
  year={2023},
  organization={IEEE}
}
}
\clearpage
\newpage

% EgoStage supplementary -- restructured appendix body; edit this file.
% Red TODOs mark information still requiring author confirmation.
% Paste after the main paper; uses the main file's preamble/bib (graphicx, booktabs, amsmath, xcolor, cleveref).
% Additional bibliography entries are provided in supplementary_references.bib.
\clearpage
\appendix
\setcounter{page}{1}
\maketitlesupplementary
\renewcommand{\thetable}{S\arabic{table}}
\renewcommand{\thefigure}{S\arabic{figure}}
\setcounter{table}{0}
\setcounter{figure}{0}
\providecommand{\supptodo}[1]{\textcolor{red}{[TODO: #1]}}

% Requires \usepackage{titletoc} in the main preamble; compile twice to populate the index.
\section*{Appendix Contents}
\startcontents[appendices]
\printcontents[appendices]{}{1}{}
\newpage

\section{\textit{EgoStage-Bench}: Annotation Pipeline and Validation}
\label{sec:s_data}\label{sec:supp_data}
%=====================================================================================================================
HD-EPIC~\cite{perrett2025hd} provides Project Aria~\cite{engel2023project} recordings with calibrated SLAM camera trajectories,
semi-dense point clouds, digital-twin fixture annotations, object-movement annotations, and human-checked hand masks.
To support joint video and hand generation, we augment these resources with reconstructed 3D hands, tracked object masks,
and per-frame hand--object interaction labels. Below, we describe each annotation stage and assess hand and object
alignment using human annotations that are not directly consumed by the pipeline.

\subsection{3D Hand Reconstruction}
\label{sec:s_hands}
\paragraph{Detection and side assignment.}
We first obtain hand proposals from Sapiens-5B~\cite{khirodkar2026sapiens2} body-part segmentation to obtain hand region annotations. At least 25\% of each proposal must overlap
HD-EPIC's predicted hand-and-arm mask. We assign left/right identity by combining four weighted votes:
the projected calibrated MPS palm position (2.5), optical-flow continuity with the previous track (3.0),
and the Sapiens and WiLoR~\cite{potamias2025wilor} detector labels (0.8 each).
For each frame, we select the highest-scoring non-overlapping left/right pair.

\paragraph{Tracking.}
Optical flow maintains an existing track for up to 5 frames without a detection, while a new track requires
two consecutive stable observations.

\paragraph{Fisheye-aware reconstruction.}
Using the Fisheye camera model, we rectify each hand into a $512{\times}512$ virtual pinhole view centred
on the unprojected bounding-box centre and spanning $2.5{\times}$ the box. Crops with less than 30\% of their
area inside the image are rejected. WiLoR predicts MANO~\cite{romero2022embodied} pose, shape, and crop-relative translation,
which we transform into the Aria camera frame. We retain a mesh only when its projected extent is at most
$3{\times}$ the box size plus 40\,px, its drift is at most one box size, and at least 30 vertices are visible.
In addition, at least 50\% of projected vertices must lie within $\max(12,\min(40,0.15\,b))$\,px of the
Sapiens hand mask, where $b$ denotes the box size.

\paragraph{2D refinement.}
We refine pose and translation against Sapiens hand keypoints that have confidence $\geq$0.5 and lie inside
the hand mask. Optimization uses Adam~\cite{kingma2014adam} with learning rate 0.025 for 100 steps, a robust reprojection loss,
and a small temporal regularizer. Pose offsets are bounded by 0.30\,rad, global rotation by 0.15\,rad,
and translation by $\pm$2.5\,cm in-plane and $\pm$12\% in depth. We hold out five joints, one per finger,
to check the refinement. An update is accepted only if the fitting error decreases by more than 1\,px,
the held-out error does not increase, silhouette IoU decreases by at most 0.01, and no keypoint moves
more than $0.25\,b$.

\paragraph{Metric placement.}
We use two tiers to place reconstructed hands in metric camera coordinates. In the \emph{calibrated tier},
the projected MPS wrist must lie within $\max(30,0.35\,b)$\,px of the detection. We then fit a 6-DoF transform
about the MPS wrist, allowing at most 0.6\,rad rotation and 8\,cm translation. The fit is accepted when
the mean and 95th-percentile reprojection errors are below $\max(8,0.06\,b)$ and $\max(20,0.15\,b)$\,px,
respectively, and the wrist displacement is below 6\,cm.

Otherwise, the \emph{PnP tier} fits translation to the hand's own 2D keypoints using a robust soft-$\ell_1$
objective and retains fits with median residual $\leq$10\,px. Where both estimates are available, the distance
between PnP and calibrated wrists has a median of 10\,mm and a 90th percentile of 25\,mm.
Temporal discontinuities are more frequent at tier transitions: wrist jumps above 10\,cm occur at 28\%
of tier-switch steps, compared with 0.18\% of steps within calibrated tracks.

\paragraph{Coverage and validity.}
The calibrated tier places 66.9\% of detected hands. Across all frame--hand slots in the training clips,
45.7\% contain a calibrated 3D hand and 77.2\% contain either a calibrated or PnP hand.
We store the placement tier and a validity flag for each hand at each frame, and exclude invalid slots
from the corresponding losses and metrics.

\subsection{Object Tracks and Hand--Object Interaction}
\label{sec:s_objects}
\paragraph{Object masks.}
We initialize object tracks from HD-EPIC's movement annotations, which specify object names, pick-up and
put-down times, and source and destination fixtures. SAM3~\cite{carion2026sam} discovers objects every 30 frames,
with up to 4 objects per seed. Each seed is propagated forward and backward from its anchor frame using
an independent memory. We merge duplicate tracks when their IoU is at least 0.9 for 3 consecutive frames.
To suppress hand leakage, we discard masks with at least 50\% of their area inside a hand mask dilated by 9\,px.

\paragraph{Candidate pairs and VLM labelling.}
We form a candidate hand--object pair when, in at least one frame of a window, the wrist or any fingertip
lies within $\max(30\,\text{px},b)$ of the object mask. OneJev-27B~\cite{onejev2026}
evaluates each candidate in non-overlapping 15-frame windows. Its visual evidence comprises the first,
middle, and last frames, the frame of closest hand approach, an unmarked target crop, and an unmarked
context view. In the marked frames, the target object is outlined and the hand is boxed.
The query separates target identity and visibility from direct contact, manipulation, and tool-mediated
contact (\cref{tab:s_prompt}). Predictions below probability 0.7 are treated as \emph{unknown}.

\paragraph{Interaction intervals.}
A window is positive if any of direct contact, manipulation, or tool-mediated contact is labelled
\emph{yes}; it is negative if all three are labelled \emph{no}. Two consecutive positive windows start
an interaction, and two consecutive negative windows end it. An unknown window preserves an ongoing
interaction in an \emph{active-occluded} state. Thus, our interaction labels describe active hand--object
engagement, including tool-mediated actions, rather than skin contact alone. Labels have a 15-frame
temporal granularity; the additional two-window persistence rule does not imply a measured boundary accuracy.

\begin{table*}[t]\centering\small\renewcommand{\arraystretch}{1.15}
\caption{\textbf{VLM query for hand--object interaction labels} (OneJev-27B, one query per hand, object and 15-frame
window). The query distinguishes target identity, visibility, and three interaction types; answers below the 0.7 probability threshold become \emph{unknown}.}
\label{tab:s_prompt}
\begin{tabular}{@{}p{0.13\linewidth}p{0.60\linewidth}p{0.21\linewidth}@{}}\toprule
 & Prompt text & Answers \\\midrule
\multicolumn{3}{@{}l}{\textit{Context given with every query}}\\
Task & Judge the specified hand--object relation in egocentric kitchen video. & -- \\
Markings & Target object has a green contour. Target hand has a labelled box. Other objects are context. & -- \\
Images & First, middle and last frame of the window and the frame of closest hand approach (marked); an unmarked crop of
the target; an unmarked context view. Also given: hand side, object name, target frame and time. & -- \\
Instruction & Judge the TARGET frame; the other frames only clarify motion and occlusion. The object name is an identity
hint, not evidence of contact. Compare the marked images with the unmarked target crop. Contact, active manipulation, and
indirect tool contact are separate questions. A clearly separated visible hand and target support no. Do not assume all
objects near a working hand are touched. & -- \\\midrule
\multicolumn{3}{@{}l}{\textit{Questions}}\\
Q1 Target kind & What does the green outlined region actually represent? Evaluate the highlighted pixels, not the intended
category. Worn sleeves are part of the wearer, not a held cloth. & object / surface / body / background / unknown \\
Q2 Visibility & At the target time, can you see enough of the labelled hand and object to judge their relation? &
clear / partial / insufficient \\
Q3 Direct contact & At the TARGET frame, does the specified hand itself touch the green-outlined target? Count a visible
grasp as contact even when fingers hide the contact patch. If the hand is separated from the target, or touches it only
with a held tool, answer no. Do not transfer contact with a different object or the other hand to this target. Use unknown
for genuinely unresolvable occlusion, not merely because touch is not instrumentally measured. & yes / no / unknown \\
Q4 Manipulation & At the TARGET frame, is the specified hand actively holding or manipulating this exact green-outlined
target? A nearby stationary object is no. A board under food is not manipulated just because the food is cut. Other-hand
activity is not evidence for this hand. & yes / no / unknown \\
Q5 Tool-mediated & At the target time, does this hand interact with this object through another held tool? Distinguish
this from directly holding the target. & yes / no / unknown \\\midrule
\multicolumn{3}{@{}l}{\textit{Decision rule}}\\
\multicolumn{3}{@{}p{0.97\linewidth}@{}}{If Q2 is \emph{insufficient}/\emph{unknown}, or Q1 is not \emph{object} or
\emph{surface}, Q3--Q5 are set to \emph{unknown}. A window is \emph{positive} if any of Q3--Q5 is \emph{yes} and
\emph{negative} if all three are \emph{no}; otherwise it is \emph{unknown}.}\\\bottomrule
\end{tabular}
\end{table*}

\subsection{Validation Against Human Annotations}
\label{sec:s_validation}
\paragraph{Hands.}
We evaluate on every human-cleaned HD-EPIC hand-contour frame that falls inside a processed clip.
The reference annotations contain 25 frames per video, yielding 5{,}475 evaluated frames and
10{,}950 frame--hand slots. Detection precision and recall are 0.973 and 0.694 overall,
and 0.977 and 0.699 on the test kitchens. Recall depends on hand size: it is 0.36 for the smallest-mask
quintile and 0.83--0.85 for mid-sized hands. Left/right swaps affect 3.5\% of matched hands,
falling to 0.5\% for calibrated hands.

To assess projected placement, we measure the fraction of reconstructed keypoints within 5\,px
of the human mask. This fraction has a mean of 85.0\% and a median of 95.2\%, with a mean of
89.7\% for calibrated hands. Pairing masks with frames from other videos reduces it to 11.4\%.
Calibrated meshes achieve silhouette precision of 0.906, compared with 0.156 under the same control.
These measurements assess 2D alignment, not metric 3D accuracy. Moreover, detection agreement is not
fully independent of the reference: proposals are gated by HD-EPIC's predicted contours, which agree
with the cleaned contours at a median IoU of 0.948.

\paragraph{Objects.}
We compare propagated object masks with HD-EPIC's association masks on 1{,}363 frames that never
served as SAM3 seeds. Median and mean IoU are 0.875 and 0.758, and 86.2\% of masks have IoU
$\geq$0.5. A larger set of 4{,}595 frames excludes seeds from the same or any earlier clip;
on this set, the corresponding values are 0.865, 0.762, and 86.8\%.
For the 221 never-seeded frames in the test kitchens, they are 0.829, 0.699, and 80.1\%.
Because propagation can use later anchors, neither selection establishes strictly causal segmentation.

\section{Implementation Details}
\label{sec:s_impl}\label{sec:supp_model}
%=====================================================================================================================

\subsection{Clip Construction and Input Format}
Each clip is a 5\,s window centred on an annotated object movement and contains 81 frames at 16\,fps.
Training and inference use the native Aria fisheye view at $704{\times}704$ resolution.
Dataset partitions and summary statistics are provided in \cref{sec:s_stats}.

\subsection{Backbone and Conditioning}
\textit{EgoStage} uses Wan2.2-Fun-5B-Control~\cite{wan2025wan,videoxfun2026}, with 30 DiT blocks,
hidden width 3072, and 24 attention heads. The VAE compresses video by $16{\times}$ spatially and
$4{\times}$ temporally; after spatial patchification, an 81-frame video at $704{\times}704$ produces
a $21{\times}22{\times}22$ DiT token grid. The input contains 196 channels: 48 noisy-video channels,
48 depth-control channels, 4 known-pixel mask channels, 48 masked-video channels, and 48 semantic channels.
We add the semantic channels with zero-initialized patch-embedding weights.

\paragraph{Scene cues.}
We render depth from the MPS semi-dense point cloud along the ground-truth camera trajectory using the
Fisheye model at $704{\times}704$. Points are retained when their inverse-distance standard deviation
is below 0.02 and distance standard deviation is below 0.20. We assign the median depth at each pixel,
normalize using the 2nd--85th percentiles of valid depths, invert the values so that nearby points appear
brighter, and fill holes. Semantic cues colour each point according to its digital-twin fixture category:
hue encodes category, saturation indicates depth agreement within 12\,cm between the twin and point cloud,
and value encodes depth. Both streams represent the static reconstruction and do not update with hand or object motion.

\paragraph{Known-pixel conditioning.}
The inpainting channels encode the initial frame and, in the object-conditioned setting, reference pixels
inside later-frame object masks eroded by 5\,px. During joint fine-tuning, half of the samples use only
the initial frame, while the remainder additionally use object pixels. Text, control latents, and reference
frames are each dropped with probability 0.1.

\subsection{Temporal Hand Decoder}
The hand decoder reads hidden states from DiT blocks 12 and 16 on the conditional pass.
After removing reference tokens, we independently apply LayerNorm and a $3072{\to}512$ linear projection
to each feature stream and sum the results. Queries identify the hand side and output frame, with
learned temporal and spatial position embeddings and a sinusoidal noise-level embedding.
The temporal queries cover frame 0 and the subsequent frames at four output frames per latent interval.

A cross-attention pooling layer followed by two attention blocks produces one token per hand per frame.
Each block contains self-attention, cross-attention, and a feed-forward network, with width 512,
8 attention heads, and feed-forward width 2048. Prediction heads output 2D keypoints, 21 wrist-relative
3D joints, camera-frame wrist position, and a hand-presence logit. Regression targets are standardized
per hand and optimized with smooth-$\ell_1$ losses; presence uses binary cross-entropy.
The respective loss weights are 1/1/1/0.1. The decoder contains 13.6\,M parameters,
0.27\% of the backbone, and is evaluated once at the final denoising step during inference.

\subsection{Training Stages and Hyperparameters}
\label{sec:s_stages}
Training follows the main paper's two-phase strategy: scene adaptation, followed by joint video--hand
training with an initial decoder warm-up. \cref{tab:s_hparams} summarizes the stage-specific settings.

\paragraph{Scene adaptation.}
Stage 1 starts from Wan2.2-Fun-5B-Control with depth conditioning and we further introduce the 48 semantic channels and fine-tune the backbone with the foreground-weighted video loss.
Rendered ground-truth hand normals provide auxiliary control during this stage.

\paragraph{Decoder warm-up and joint training.}
We perform decoder warm-up (5{,}000 steps) with the frozen Stage-1 DiT features. In Stage 2, we jointly optimize the backbone
and decoder (6{,}000 steps) using the foreground-weighted video loss and the hand loss. Consequently, the final model
predicts hands without receiving future hand motion as input.

\begin{table*}[t]
\centering
\footnotesize
\setlength{\tabcolsep}{4pt}
\renewcommand{\arraystretch}{0.95}
\caption{\textbf{Training hyperparameters.} Hyperparameters for each stage of our two-stage training procedure.}
\label{tab:s_hparams}
\begin{tabular}{@{}lll@{}}\toprule
 & Stage 1 & Stage 2 \\
 & Scene adaptation & Warm-up + Joint fine-tuning \\\midrule
Initialization & Wan2.2-Fun-5B-Control & Stage 1 trained backbone \\
Trainable & backbone + 48 semantic channels & backbone + decoder \\
Training clips & 9{,}025 & 9{,}025 \\
Steps & 4{,}000 & 5{,}000 (warm-up) + 6{,}000 (joint) \\
GPUs/Global batch & 4 & 4 \\
Learning rate & $1.5{\times}10^{-5}$ & $1.5{\times}10^{-5}$; decoder $3{\times}10^{-4}$ \\
Gradient clipping & 0.05 & 0.05 backbone / 1.0 decoder \\
$\lambda_\text{fg}$ / $\lambda_\text{hand}$ & 10 / -- & 10 / 0.1 \\
Hand normals in control & yes & no \\\bottomrule
\end{tabular}
\end{table*}

\subsection{Inference}
\label{sec:s_inference}
We generate each clip independently using the flow-matching Euler sampler with 40 steps,
shift 5, and classifier-free guidance 4.0. The task description supplies the text prompt,
and each output contains 81 frames at $704{\times}704$ resolution. We use 3 seeds to perform our evaluations.
\cref{sec:s_cost} reports inference time and memory usage.

\section{Evaluation Protocol and Baselines}
\label{sec:s_eval}\label{sec:supp_eval}
%=====================================================================================================================

\subsection{Statistics and Splits}
\label{sec:s_stats}

We train on 9{,}025 clips from seven kitchens and evaluate on 500 clips from two unseen kitchens,
with 250 clips per test kitchen. Neither test kitchen is used for training or model selection.
\cref{tab:s_stats} summarizes hand visibility, object diversity, and motion statistics for both splits.

\begin{table}[t]\centering\small\setlength{\tabcolsep}{4pt}
\caption{\textbf{Train vs.\ test clips.} Displacement is HD-EPIC's annotated 3D object displacement; heading sweep is the
range of camera (head) yaw over the clip; handled objects are distinct annotated objects visible in the clip.}
\label{tab:s_stats}
\resizebox{\columnwidth}{!}{%
\begin{tabular}{lrr}\toprule
 & Train & Test \\\midrule
Clips & 9{,}025 & 500 \\
Frames with $\geq$1 hand / both hands & 94.4 / 69.9\% & 94.0 / 71.0\% \\
Handled objects per clip (median) & 3 & 3 \\
Object displacement (median; $>$1\,m) & 0.21\,m; 20\% & 0.14\,m; 12.8\% \\
Heading sweep (median; $>$90$^\circ$) & 47$^\circ$; 27\% & 38$^\circ$; 15.2\% \\
Move ends on another fixture & 43\% & 32.6\% \\
Whole move inside the clip & 53\% & 45.6\% \\\bottomrule
\end{tabular}}\end{table}

\subsection{Comparison Settings and Common Scoring}
The baselines differ in camera model, resolution, frame rate, prediction horizon, and conditioning inputs.
We preserve their input interfaces where possible and align their outputs for scoring.
The protocol below applies to baseline comparisons; ablations use the whole-fisheye support specified
in \cref{sec:s_abl}.

\paragraph{Spatial alignment.}
Each baseline generates in its native spatial and temporal domain. To compute pixel-wise metrics against the
500 HD-EPIC test reference videos at $704{\times}704$ and 16\,fps, pinhole outputs are mapped into the fisheye
reference view using the inverse camera model and scored on the shared valid field of view, eroded with a
$5{\times}5$\,px kernel.

\paragraph{Temporal alignment.}
We match native outputs to reference timestamps by nearest-frame sampling, without interpolation.
Full-clip comparisons use an 81-frame reference grid.
For HandWorld (both hands-given and hands-generated settings), we evaluate on its native generated frames
against the corresponding reference timestamps.

\paragraph{Conditioning and statistical comparisons.}
We use released checkpoints for all baselines. DWM, EgoSim, and HandWorld (hands-given) receive ground-truth
future hands along with ground-truth viewpoint/camera information (via rendered scene views or camera trajectories).
\textit{EgoStage} receives the camera path and predicts hands. Each comparison table is produced by a common
scoring run across its methods.

\subsection{Video and Region Metrics}
We measure video fidelity using PSNR, SSIM, and LPIPS.
Scores are computed within the shared spatial support and averaged over evaluated frames;
LPIPS uses 13 evenly spaced frames. Region-specific scores use reference hand and object masks. For hand appearance,
CLIP$_\text{hand}$ measures cosine similarity between CLIP ViT-L/14 features of generated and reference crops.

\subsection{3D Hand Evaluation}
For hand forecasting, both \textit{EgoStage} and HandWorld receive the first frame as the observed input,
without future reference hand poses. Following the HandWorld~\cite{handworld} evaluation setting,
we score 12 keypoints---the wrist and five fingertips of each hand in their corresponding frames. Errors are averaged over valid frames, hands, and clips.

\paragraph{Sampling and aggregation.} For ``best-of-three'' evaluation, we select the best score independently
for each clip and metric from samples generated with 3 seeds.

\subsection{Baselines}
\paragraph{DWM.}
DWM~\cite{kim2026dexterous} conditions on a static-scene video and a hand-mesh video. Since static 3D-Gaussian scene renders
are unavailable for our clips, we construct its scene input by removing hands from the underlying ground-truth reference frames.
Ground-truth MANO meshes are rendered using DWM's hand colours. Generation uses 50 sampling steps
and guidance 6.0, with outputs written at 8\,fps.

\paragraph{EgoSim.}
EgoSim~\cite{hao2026egosim} uses a first-frame point cloud reprojected along the camera trajectory.
We construct this input from MPS points that lie in front of the camera and within 3\% of the
frame-0 depth buffer. Points are coloured using the hand-inpainted initial frame and reprojected
along the ground-truth camera path. We fill small cracks and retain large holes as missing regions
in EgoSim's mask. No geometry is added from later frames. Generation uses 50 sampling steps.

\paragraph{HandWorld.}
HandWorld~\cite{handworld} generates 49 frames at 30\,fps from an initial frame, covering approximately
1.6\,s; the main-paper video comparison evaluates based on the native generated frames on our reference grid.
Further, as a sanity check, we evaluate on a full clip by chaining generations to cover 5\,s and resampling
to 81 frames. Both variants use 50 sampling steps and guidance 1.0 (\cref{tab:s_hwchain}).

\subsection{Cross-Dataset Evaluation}
\label{sec:s_crossdomain}
We evaluate on 100 randomly sampled EgoDex~\cite{hoque2026egodex} test clips following
EgoSim~\cite{hao2026egosim} and DWM's~\cite{kim2026dexterous} 48 released real-world clips, using the
HD-EPIC model and inference settings. Scene conditioning uses hand-free metric
depth from Depth Anything 3 (DA3)~\cite{lin2025depth}: EgoDex uses a frame-0 point cloud rendered along the ground-truth
camera path, while DWM uses depth from its released static 3D Gaussian Splatting (3DGS) renders.
Without fixture labels, the semantic stream uses the training-time encoding for
uncategorized pixels---a grayscale copy of depth---and adds no semantic information.

Generation uses the reference initial frame and camera path, with a generic prompt
for EgoDex and released rewritten prompts for DWM. DWM reference hands are estimated
from ground-truth videos using WiLoR~\cite{potamias2025wilor}. For the fine-tuned EgoDex
3D hand results reported in the main paper, we fine-tune the model on 10{,}000 randomly sampled EgoDex training clips.

%%%%%%%%%%%%%%%%%%%%%%%%%%%%%%%%%%%%%%%%%%%%%%%%%%%%%%%%%%%%%%%%%%%%%%%%%%%%%%%%%%%%%%%%%%%%%%%%%%%%%%%%%
\begin{table}[t]
\centering
\caption{\textbf{Effect of joint 3D hand supervision.}
Video generation quality with and without the 3D hand decoder, using matched training budgets with first-frame reference on test clips (single-seed matched-budget ablation).}
\label{tab:handhead}
\footnotesize
\setlength{\tabcolsep}{4pt}
\renewcommand{\arraystretch}{1.07}
\begin{tabular*}{\columnwidth}{@{\extracolsep{\fill}}lcc@{}}
\toprule
Model & Hand PSNR $\uparrow$ & CLIP$_{\rm hand}$ $\uparrow$   \\
\midrule
w/o hand head  & 15.58 & 0.853  \\
EgoStage       & \textbf{15.77} & \textbf{0.856}  \\
\bottomrule
\end{tabular*}
\end{table}
%%%%%%%%%%%%%%%%%%%%%%%%%%%%%%%%%%%%%%%%%%%%%%%%%%%%%%%%%%%%%%%%%%%%%%%%%%%%%%%%%%%%%%%%%%%%%%%%%%%%%%%%%

%%%%%%%%%%%%%%%%%%%%%%%%%%%%%%%%%%%%%%%%%%%%%%%%%%%%%%%%%%%%%%%%%%%%%%%%%%%%%%%%%%%%%%%%%%%%%%%%%%%%%%%%%
\begin{table}[t]\centering\small\setlength{\tabcolsep}{3pt}
\caption{\textbf{Foreground weighting.} Ablation showing the effect of foreground weighting loss on HOI region video quality (un-dilated hand mask on the full fisheye view).}
\label{tab:s_fg}
\begin{tabular}{lcc}\toprule
 & $\lambda_\text{fg}{=}10$ & $\lambda_\text{fg}{=}0$ \\\midrule
Hand PSNR (hand mask)$\uparrow$ & \textbf{16.74} & 16.41 \\
\bottomrule
\end{tabular}
\end{table}
%%%%%%%%%%%%%%%%%%%%%%%%%%%%%%%%%%%%%%%%%%%%%%%%%%%%%%%%%%%%%%%%%%%%%%%%%%%%%%%%%%%%%%%%%%%%%%%%%%%%%%%%%

\section{Additional Results, Ablations, and Computational Cost}
\label{sec:s_abl}\label{sec:supp_quant}
%=====================================================================================================================
We first examine joint hand decoding and foreground weighting, and the hand information available in intermediate diffusion features. We also report full-clip
comparisons with chained HandWorld and computational cost.
The joint-decoder and foreground-loss comparisons use matched initialization, training data,
and training duration, changing one component at a time. Both are evaluated without object conditioning
on the 500 test clips and a common scoring run for each comparison.

\subsection{Effect of Joint Hand Supervision}
We investigate whether structured 3D hand supervision improves video generation quality (\cref{tab:handhead}) by comparing \textit{EgoStage} against a video-only variant without the 3D hand decoder, using the same scene-conditioned initialization and training budget. We evaluate without future object-pixel conditioning, requiring the model to infer hand appearance and localization from its learned video representations. Joint supervision improves hand-region PSNR from 15.58 to 15.77\,dB and CLIP$_{\rm hand}$ from 0.853 to 0.856. These improvements suggest that 3D hand supervision encourages more hand-aware diffusion representations, supporting similar findings in HandWorld~\cite{handworld} on the benefits of jointly modeling hand motion and video.

\subsection{Foreground-Weighted Video Loss}
We compare foreground weighting ($\lambda_\text{fg}{=}10$) with a uniform video loss
($\lambda_\text{fg}{=}0$), keeping the remaining training configuration fixed
(\cref{tab:s_fg}). Weighting the hand and forearm region improves hand PSNR by
approximately 0.3\,dB under the hand mask, demonstrating
improved pixel-level accuracy in these regions.

%%%%%%%%%%%%%%%%%%%%%%%%%%%%%%%%%%%%%%%%%%%%%%%%%%%%%%%%%%%%%%%%%%%%%%%%%%%%%%%%%%%%%%%%%%%%%%%%%%%%%%%%%%
\begin{table*}[ht!]\centering\small\setlength{\tabcolsep}{4pt}
\caption{\textbf{Full-clip comparison with chained HandWorld.} Sanity check chaining HandWorld generations to match our 5\,s output. Evaluated on the shared HandWorld--EgoStage spatial support over all 81 frames.}
\label{tab:s_hwchain}
\begin{tabular}{lccccc}\toprule
 & \multicolumn{3}{c}{Full frame} & \multicolumn{2}{c}{Hand region} \\
\cmidrule(lr){2-4}\cmidrule(lr){5-6}
Method & PSNR$\uparrow$ & SSIM$\uparrow$ & LPIPS$\downarrow$ & PSNR$\uparrow$ & LPIPS$\downarrow$ \\\midrule
HandWorld, ground-truth hands & 15.47 & 0.569 & 0.531 & 14.63 & 0.385 \\
HandWorld, generated hands & 15.47 & 0.558 & 0.525 & 14.47 & 0.394 \\
\textit{EgoStage} (no object conditioning) & \textbf{18.56} & \textbf{0.665} & \textbf{0.339} & \textbf{15.24} & \textbf{0.323} \\\midrule
\textcolor{gray}{\textit{EgoStage}} & \textcolor{gray}{20.15} & \textcolor{gray}{0.712} & \textcolor{gray}{0.283} & \textcolor{gray}{16.20} & \textcolor{gray}{0.264} \\\bottomrule
\end{tabular}
\end{table*}
%%%%%%%%%%%%%%%%%%%%%%%%%%%%%%%%%%%%%%%%%%%%%%%%%%%%%%%%%%%%%%%%%%%%%%%%%%%%%%%%%%%%%%%%%%%%%%%%%%%%%%%%%%

%%%%%%%%%%%%%%%%%%%%%%%%%%%%%%%%%%%%%%%%%%%%%%%%%%%%%%%%%%%%%%%%%%%%%%%%%%%%%%%%%%%%%%%%%%%%%%%%%%%%%%%%%%
\begin{table}[ht!]
\centering\small
\setlength{\tabcolsep}{4pt}
\caption{\textbf{Frozen-backbone hand read-out by DiT block.}
We probe features from the frozen Stage-1 backbone to select layers for the hand decoder.
Wrist and articulation errors are reported in mm.}
\label{tab:s_probe}
\begin{tabular}{lcc}\toprule
Block & Wrist$\downarrow$ & Articulation$\downarrow$ \\\midrule
2  & 132.3 & 50.0 \\
8  & 69.8  & 38.7 \\
12 & \textbf{61.0} & \textbf{33.0} \\
16 & 61.1  & 34.3 \\
20 & 69.9  & 40.1 \\
26 & 69.5  & 40.6 \\\bottomrule
\end{tabular}
\end{table}
%%%%%%%%%%%%%%%%%%%%%%%%%%%%%%%%%%%%%%%%%%%%%%%%%%%%%%%%%%%%%%%%%%%%%%%%%%%%%%%%%%%%%%%%%%%%%%%%%%%%%%%%%%

\subsection{Intermediate Features for Hand Decoding}
We compare hand read-outs from different DiT blocks using a frozen
Stage-1 backbone on a separate validation set (\cref{tab:s_probe}).
These results guide layer selection and are not directly comparable
to the held-out test-set errors reported in the main paper.
Intermediate features yield the lowest errors among the tested blocks: block 12 achieves
61.0\,mm wrist error and 33.0\,mm articulation error. Block 16 performs similarly, while earlier and later
blocks produce larger errors. These results motivate the use of intermediate features and show
that decoder warm-up can establish a useful hand predictor before joint fine-tuning.

\subsection{Full-Clip Results with Chained HandWorld}
We evaluate chained HandWorld over
all 81 reference frames (\cref{tab:s_hwchain}). This complements the main paper's short-window
comparison and uses a distinct temporal evaluation domain. Without object conditioning,
\textit{EgoStage} achieves better scores than both chained variants on every reported metric. We report object-conditioned
\textit{EgoStage} separately because it receives additional reference pixels.

\subsection{Backbone Scaling}
\label{sec:s_scaling}

Scaling the EgoStage backbone from 5B to 14B improves all reported metrics
(\cref{tab:egostage_5b_14b}). Full-video PSNR increases by 3.48\,dB and SSIM
by 0.093, while LPIPS decreases from 0.296 to 0.219. Hand-region quality
also improves, with a 2.64\,dB PSNR gain and LPIPS decreasing from 0.261
to 0.184. These results suggest that our scene-conditioned generation framework can benefit from increased backbone capacity.

\begin{table}[t]
\centering
\small
\setlength{\tabcolsep}{4pt}
\caption{\textbf{Backbone scaling experiment.} EgoStage with a 5B vs.\ 14B backbone on the test set (single-seed matched scaling evaluation).}
\label{tab:egostage_5b_14b}
\begin{tabular}{l ccc cc}
\toprule
 & \multicolumn{3}{c}{Full video} & \multicolumn{2}{c}{Hand region} \\
\cmidrule(lr){2-4} \cmidrule(lr){5-6}
Method & PSNR$\uparrow$ & SSIM$\uparrow$ & LPIPS$\downarrow$ & PSNR$\uparrow$ & LPIPS$\downarrow$ \\
\midrule
EgoStage (5B)  & 20.46 & 0.729 & 0.296 & 16.63 & 0.261 \\
EgoStage (14B) & \textbf{23.94} & \textbf{0.822} & \textbf{0.219} & \textbf{19.27} & \textbf{0.184} \\
\bottomrule
\end{tabular}
\end{table}

\subsection{Computational Cost}
\label{sec:s_cost}
\paragraph{Training.}
Scene adaptation takes 7.8\,h for 4{,}000 steps, followed by 17.3\,h for decoder
warm-up and joint fine-tuning (11{,}000 steps), totaling 25.1\,h using four NVIDIA RTX PRO 6000 GPUs (96\,GB).
\paragraph{Inference.} One clip takes about 58\,s on a single NVIDIA RTX PRO 6000 (96\,GB) with a peak memory of
33\,GB, both with and without object conditioning; the hand decoder adds one forward pass of a 13.6\,M-parameter
module.

\section{Qualitative Results and Limitations}
\label{sec:s_qual}\label{sec:supp_qual}

\subsection{Additional Qualitative Results}
\label{sec:s_qualitative}
\begin{figure*}[p]
\centering
\includegraphics[width=0.88\textwidth,height=0.80\textheight,keepaspectratio]{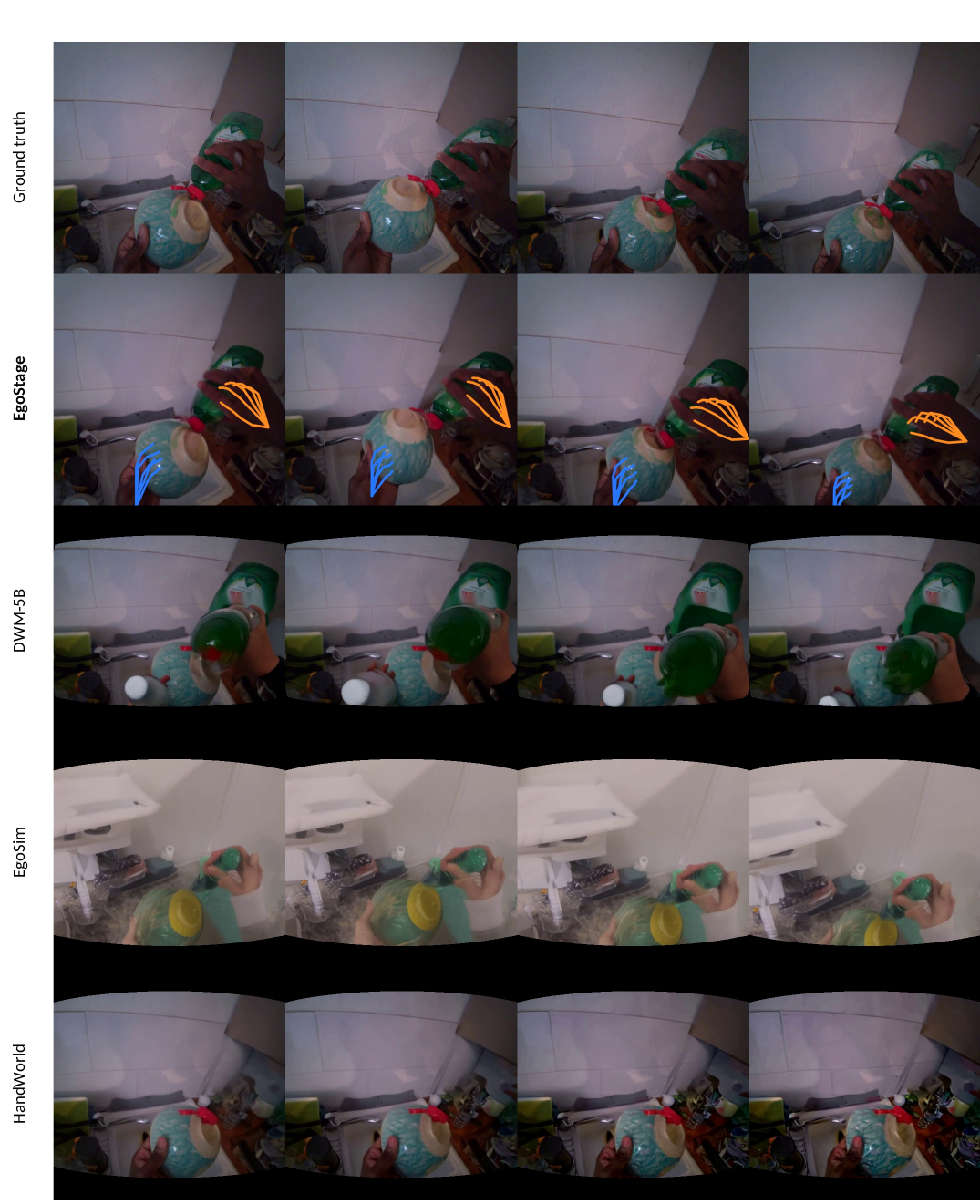}
\caption{\textbf{Bimanual bottle-and-bowl interaction.} EgoStage preserves object appearance and coordinated hand motion, while baselines exhibit object or interaction inconsistencies.}
\label{fig:success_01}
\end{figure*}

\begin{figure*}[p]
\centering
\includegraphics[width=0.88\textwidth,height=0.80\textheight,keepaspectratio]{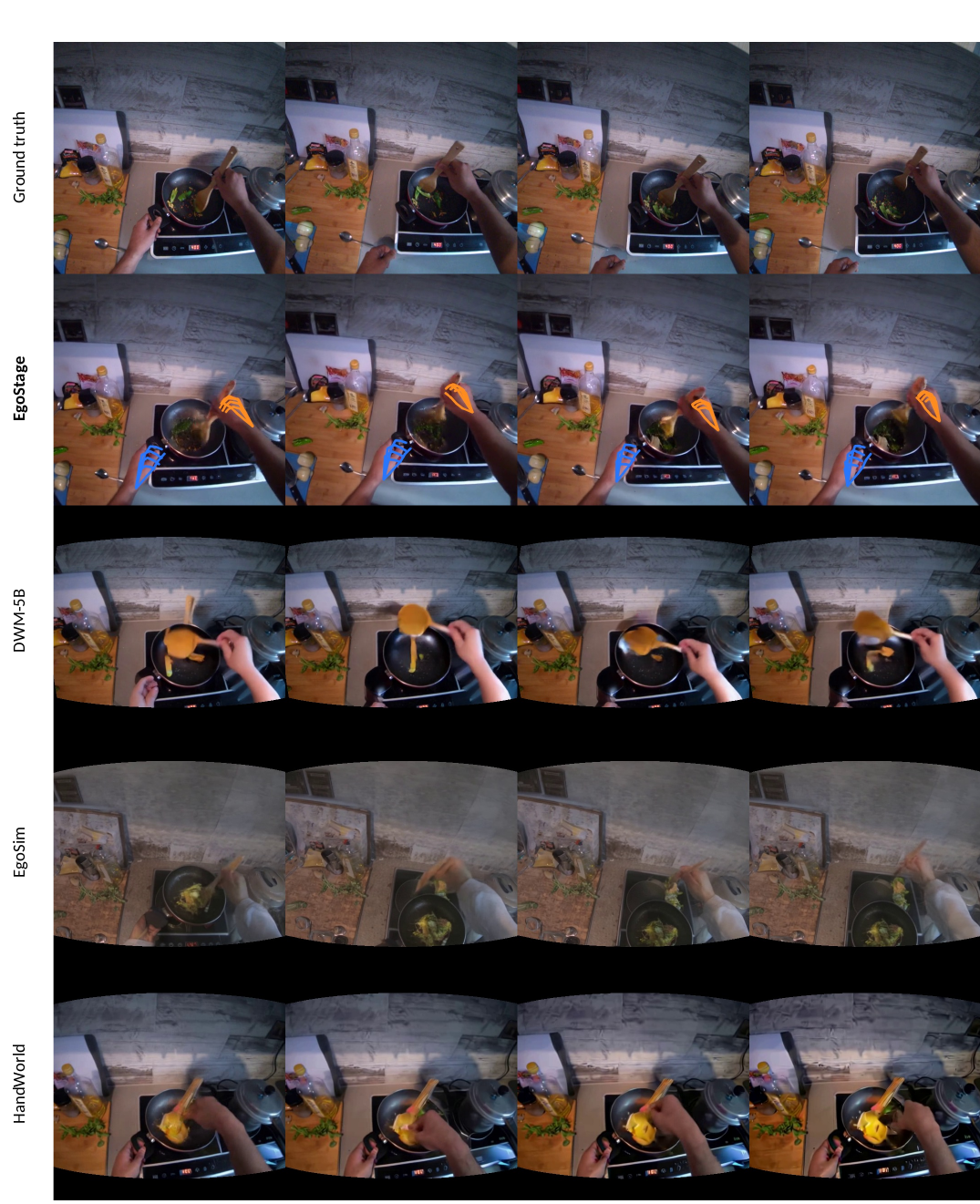}
\caption{\textbf{Stirring in a pan.} EgoStage maintains the utensil and stove layout during stirring, while baselines alter their appearance or show limited motion.}
\label{fig:success_02}
\end{figure*}

\begin{figure*}[p]
\centering
\includegraphics[width=0.88\textwidth,height=0.80\textheight,keepaspectratio]{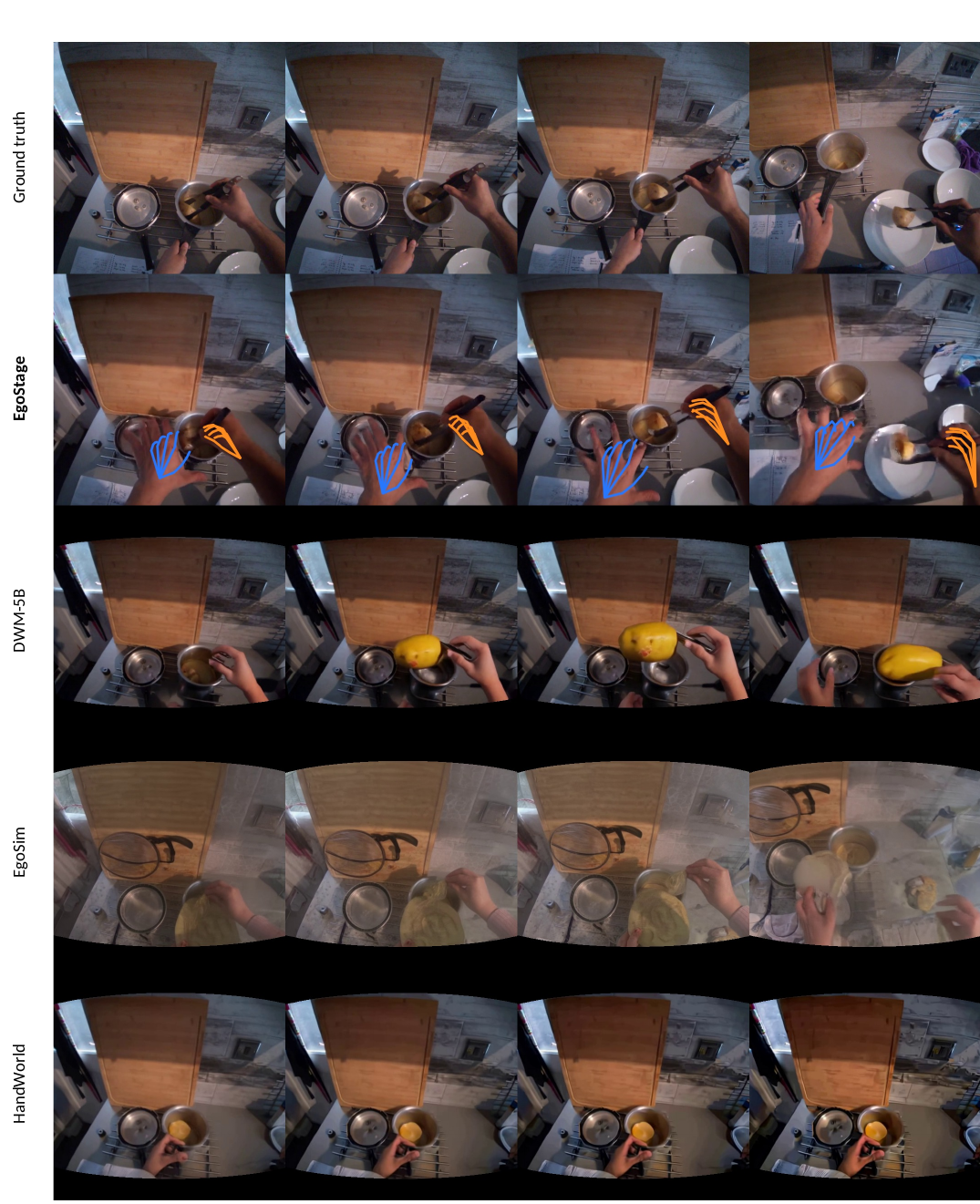}
\caption{\textbf{Utensil interaction with a metal bowl.} EgoStage preserves the bowl and utensil during hand motion, while baselines exhibit object substitutions or scene distortion.}
\label{fig:success_03}
\end{figure*}

\begin{figure*}[p]
\centering
\includegraphics[width=0.88\textwidth,height=0.80\textheight,keepaspectratio]{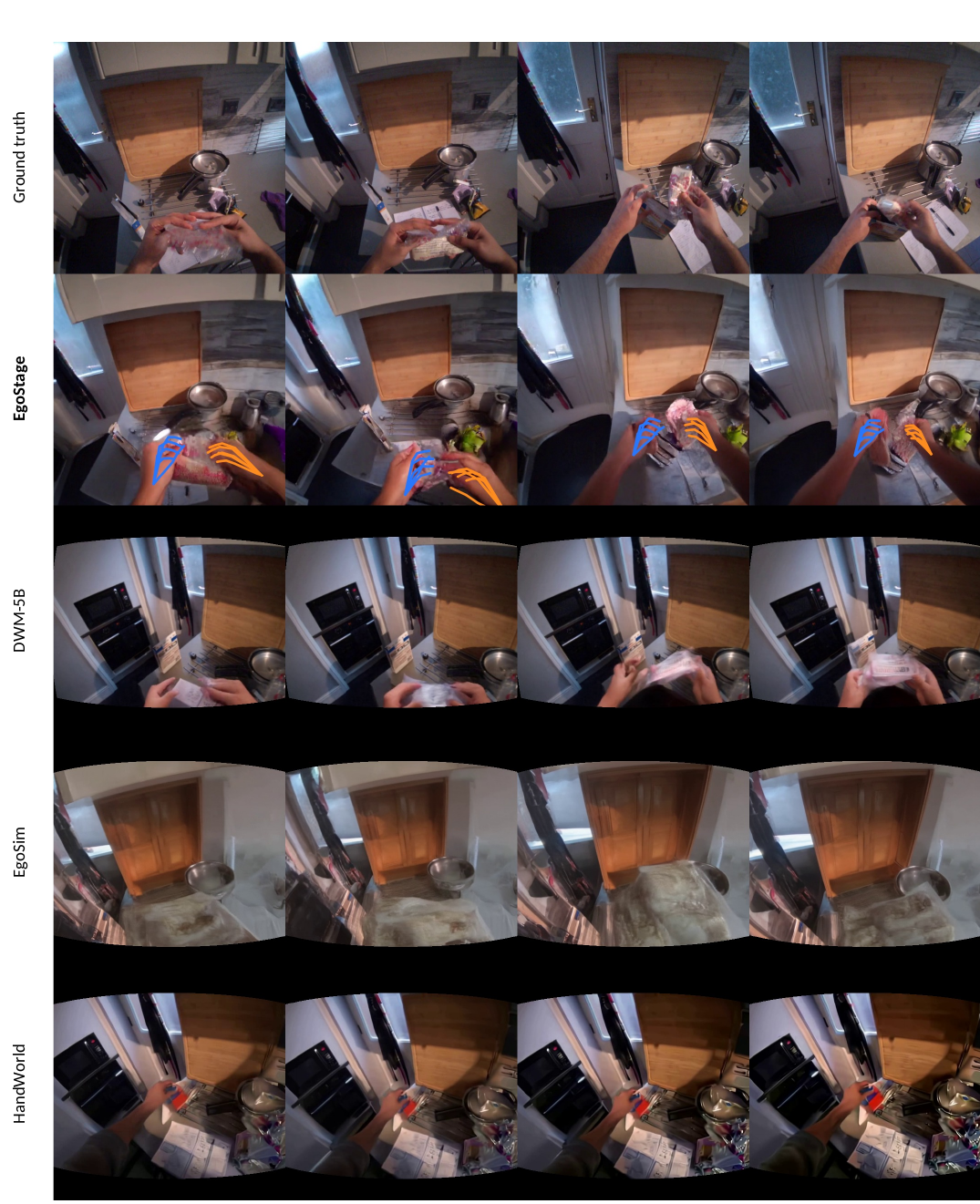}
\caption{\textbf{Bimanual package manipulation.} EgoStage retains the package between the hands under viewpoint changes, while baselines show appearance drift or incomplete interactions.}
\label{fig:success_04}
\end{figure*}

\begin{figure*}[p]
\centering
\includegraphics[width=0.88\textwidth,height=0.80\textheight,keepaspectratio]{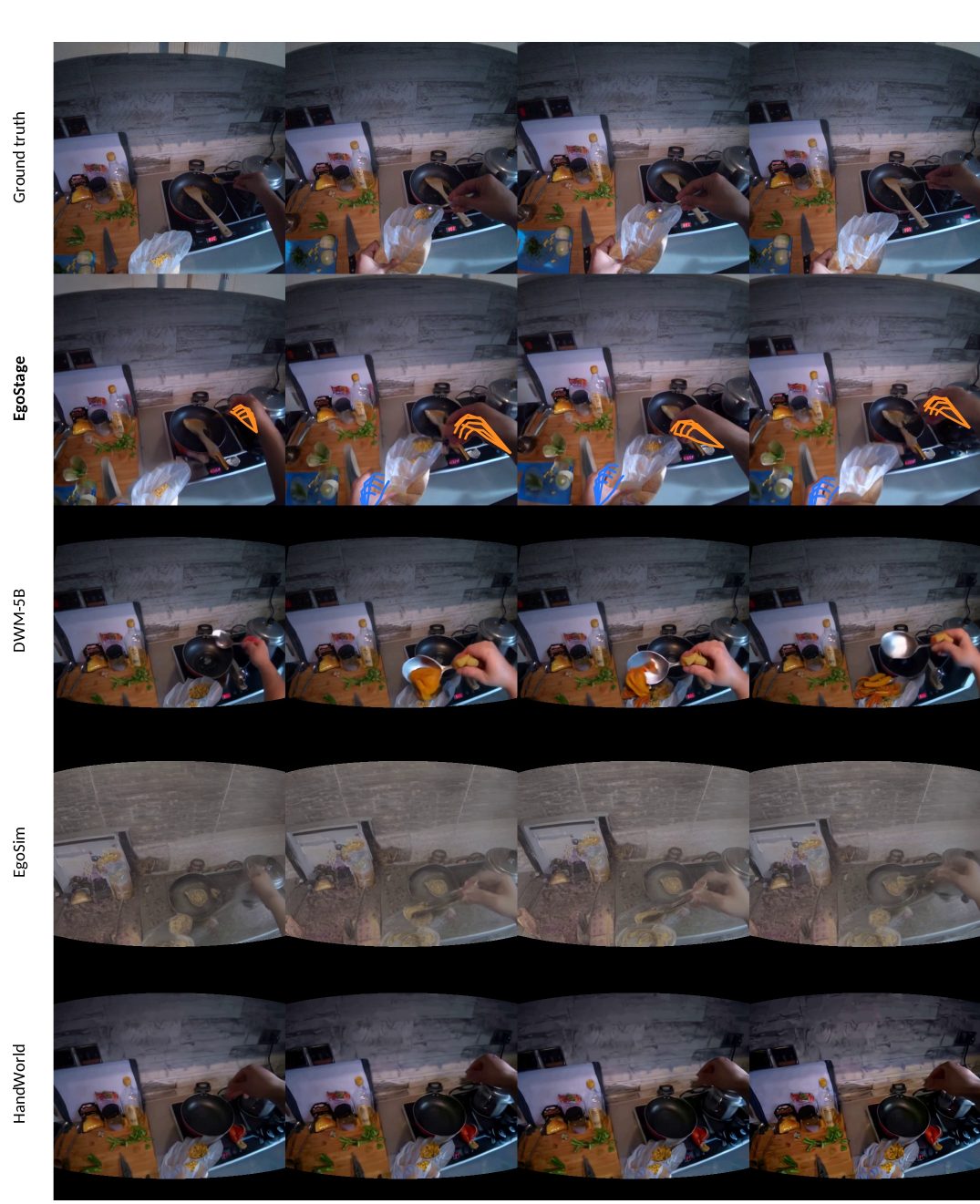}
\caption{\textbf{Transferring an ingredient toward a pan.} EgoStage preserves the bag and spoon during the interaction, while baselines alter the objects or surrounding scene.}
\label{fig:success_05}
\end{figure*}

\begin{figure*}[p]
\centering
\includegraphics[width=0.88\textwidth,height=0.80\textheight,keepaspectratio]{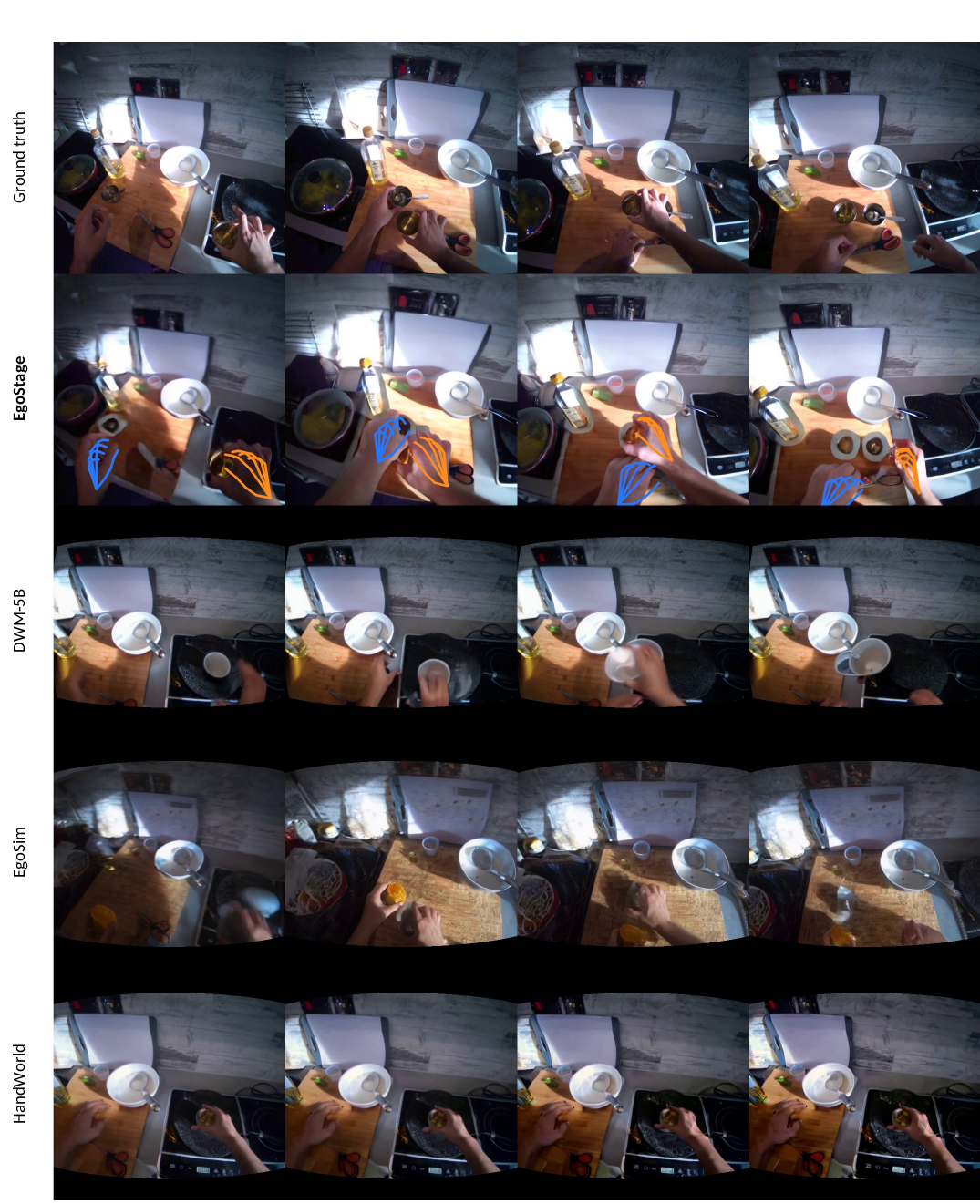}
\caption{\textbf{Container manipulation on a worktop.} EgoStage maintains the container through changing hand configurations, while baselines substitute objects or show limited motion.}
\label{fig:success_06}
\end{figure*}

\cref{fig:success_01,fig:success_02,fig:success_03,fig:success_04,fig:success_05,fig:success_06}
compare EgoStage with DWM-5B~\cite{kim2026dexterous}, EgoSim~\cite{hao2026egosim}, and HandWorld~\cite{handworld} on held-out kitchen clips.
These examples illustrate video generation across bimanual manipulation
and utensil use. EgoStage generally preserves the manipulated objects and surrounding
scene while generating hand motion consistent with the interaction; baseline outputs
exhibit object substitutions, appearance drift, or limited action progression.
Blue and orange overlays show EgoStage's predicted left and right 3D hands, respectively.
All methods are shown at matched timestamps, with baseline conditioning following the evaluation protocols described above.

\subsection{Failure Cases and Limitations}
\begin{figure*}[t]
\centering
\includegraphics[width=\textwidth]{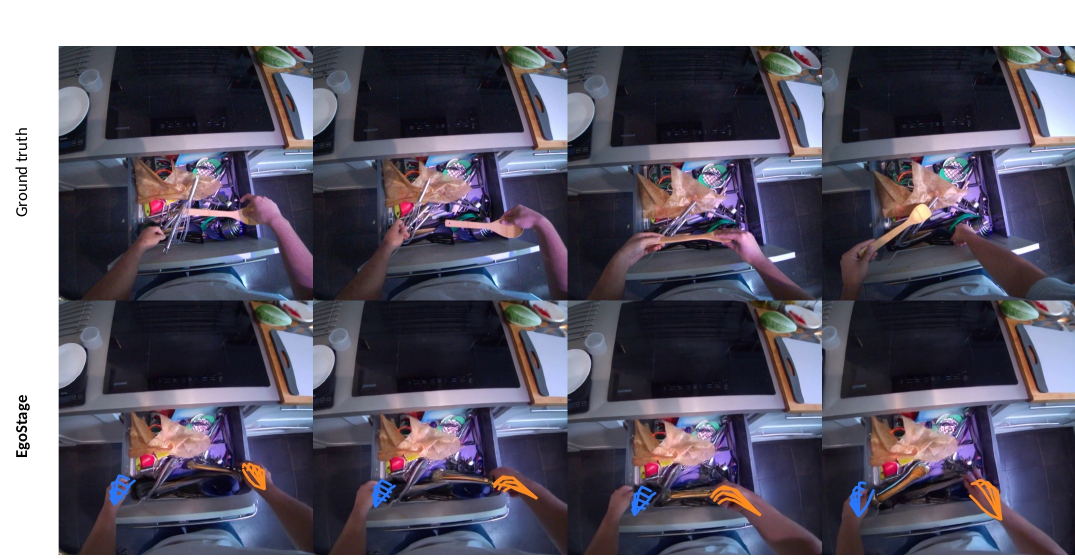}
\caption{\textbf{Hand placement error.} Ground truth (top) and object-conditioned EgoStage (bottom) at matched timestamps. The reference shows the spatula being lifted from the drawer, whereas EgoStage keeps both hands low and places the right hand near the image boundary. This illustrates that object-pixel conditioning does not uniquely determine the hand trajectory.}
\label{fig:failure_hand_placement}
\end{figure*}

\begin{figure*}[t]
\centering
\includegraphics[width=\textwidth]{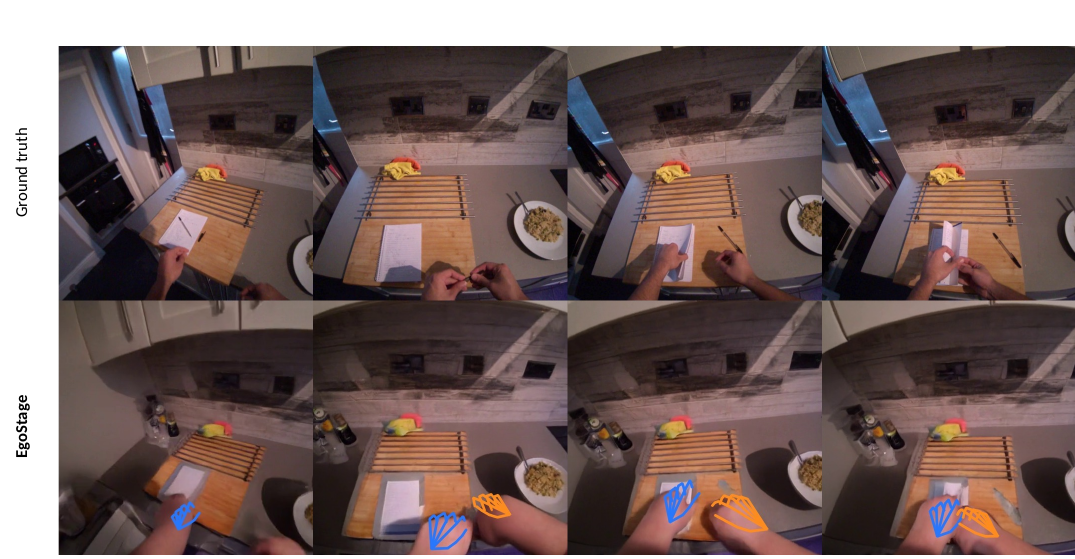}
\caption{\textbf{Object appearance and pose drift.} Ground truth (top) and object-conditioned EgoStage (bottom) at matched timestamps. The generated notebook loses its appearance and pose, and the pen is not preserved in the generated hand. This illustrates difficulty maintaining fine object details and their interaction with the hands, even with object-pixel conditioning.}
\label{fig:failure_object_drift}
\end{figure*}

\begin{figure*}[t]
\centering
\includegraphics[width=\textwidth]{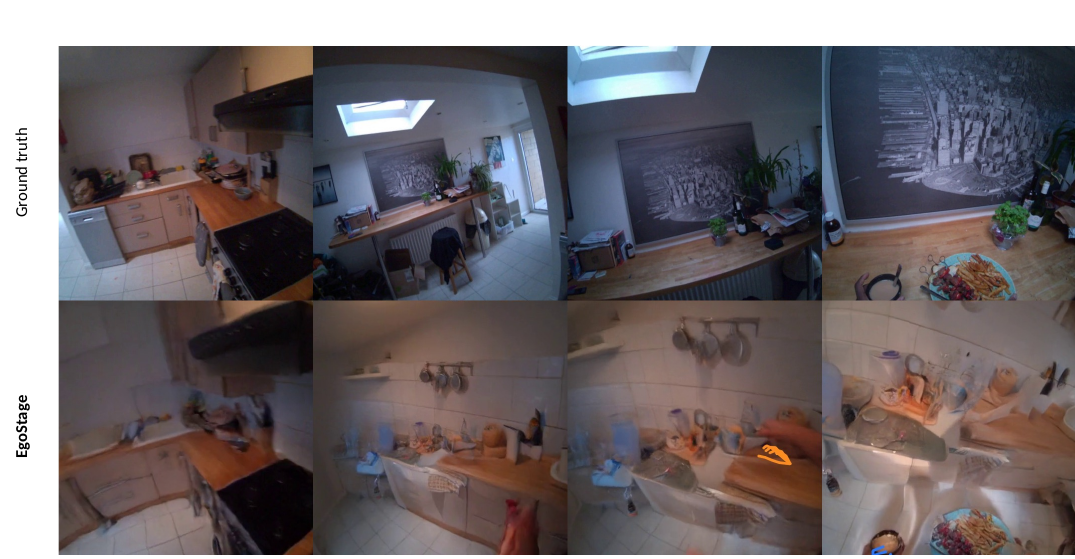}
\caption{\textbf{Scene inconsistency under large camera rotation.} Ground truth (top) and object-conditioned EgoStage (bottom) at matched timestamps. During a head turn of approximately $126^{\circ}$, the reference reveals an adjoining room, while EgoStage continues to synthesize kitchen surfaces. This suggests insufficient grounding of newly revealed scene content under large viewpoint changes.}
\label{fig:failure_camera_rotation}
\end{figure*}

\begin{figure*}[t]
\centering
\includegraphics[width=\textwidth]{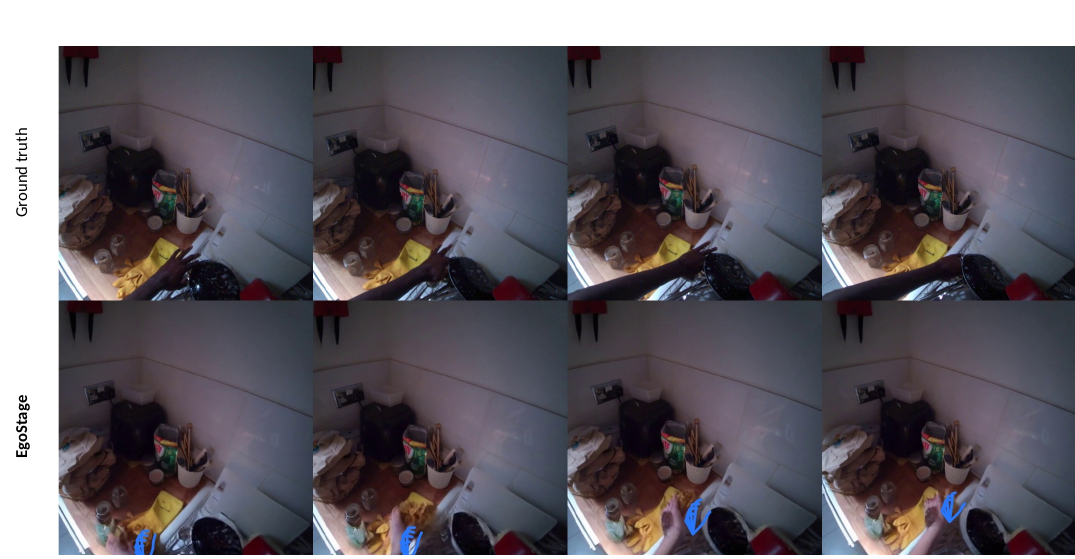}
\caption{\textbf{Incorrect hand and interaction target.} Ground truth (top) and object-conditioned EgoStage (bottom) at matched timestamps. The reference right hand reaches toward the pan, whereas EgoStage generates a left-hand reach toward the cloth and changes the skin appearance. This illustrates that scene and object cues do not uniquely specify the acting hand or interaction target.}
\label{fig:failure_wrong_hand}
\end{figure*}

Our failure cases illustrate limitations in hand motion, object consistency, and scene grounding.
Generated hands may remain near their initial position instead of completing the intended lift
(\cref{fig:failure_hand_placement}), while manipulated objects may lose their appearance or pose
(\cref{fig:failure_object_drift}). Large camera rotations can produce scene content inconsistent
with the reference (\cref{fig:failure_camera_rotation}). The model may also generate the wrong
acting hand or interaction target (\cref{fig:failure_wrong_hand}). These examples highlight that
scene and object conditioning alone do not ensure accurate interaction dynamics or consistency
under large viewpoint changes.

\paragraph{Future Work.} Future work can focus on maintaining a consistent interaction state as the
hands, objects, and viewpoint evolve. For example, combining explicit object-state tracking
with contact-aware hand modeling could help preserve object identity and pose
while improving hand motion and target selection. Incorporating these changes
into a persistent scene representation could further support consistency under
large camera rotations. Together, these capabilities would provide a foundation
for multi-step generation conditioned on previously generated outputs, where
errors and scene changes must be tracked across successive actions. This would
bring scene-grounded generation closer to personalized AR/VR environments for
procedural skill learning.

% \clearpage
% \newpage

% {
%     \small
%     \bibliographystyle{ieeenat_fullname}
%     \bibliography{supp}
% }

% End of appendix body. Keep the main document's bibliography and \end{document} outside this file.

\relax 

\end{document}